\RequirePackage{fix-cm}
\documentclass[a4paper]{onethree}
\usepackage{amsmath,amssymb,adjustbox,enumitem,float,needspace}
\usepackage{flexpt-layout}
\newcommand{\shortcite}[1]{\citep{#1}}
\hypersetup{pdftitle={FlexPT: Learning Flexible Point Transformers with FlexBuckets},
pdfauthor={Qinghe Liu, Shuai Zhang, Peiqi Tian, Qingyu Li, Wufan Zhao}}
\begin{document}
\thispagestyle{plain}
\noindent\begin{minipage}[b]{.46\textwidth}
\includegraphics[width=38mm]{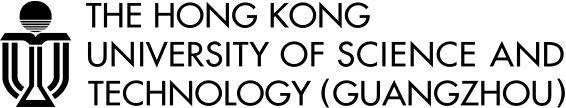}
\end{minipage}\hfill
\begin{minipage}[b]{.50\textwidth}\raggedleft
\includegraphics[width=49mm]{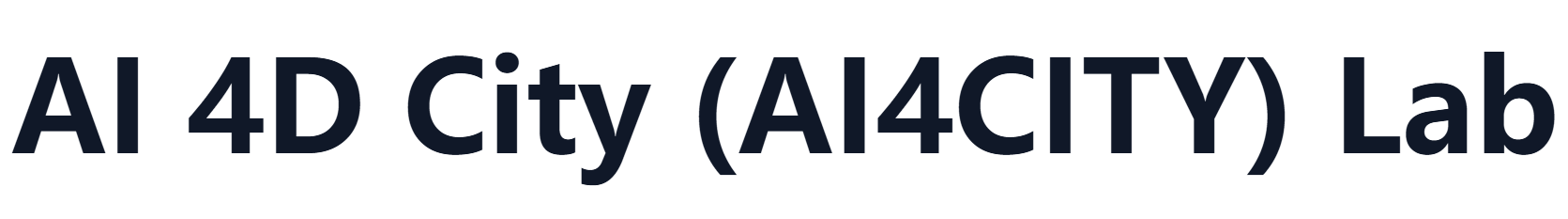}
\end{minipage}
\par\vspace{5pt}
{\color{onethreeblue}\hrule height .5pt}
\vspace{13pt}
\begin{center}
{\sffamily\fontsize{19}{22}\selectfont
FlexPT: Learning Flexible Point\\
Transformers with FlexBuckets\par}
\vspace{12pt}
{\sffamily\fontsize{10}{12}\selectfont
Qinghe Liu$^{1,2,*}$\quad Shuai Zhang$^{1,*}$\quad Peiqi Tian$^3$\quad
Qingyu Li$^2$\quad Wufan Zhao$^{1,\dagger}$\par}
\vspace{7pt}
{\fontfamily{bytesansmedium}\fontsize{9}{11.5}\selectfont
$^1$The Hong Kong University of Science and Technology (Guangzhou)\\
$^2$The Chinese University of Hong Kong, Shenzhen\\
$^3$University of Chinese Academy of Sciences\par}
\vspace{5pt}
{\fontsize{8.6}{11}\selectfont $^*$Equal contribution.\quad
$^\dagger$Corresponding author.\\[2pt]
\href{mailto:qingheliu@link.cuhk.edu.cn}{qingheliu@link.cuhk.edu.cn}\quad
\href{mailto:wufanzhao@hkust-gz.edu.cn}{wufanzhao@hkust-gz.edu.cn}\par}
\end{center}
\vspace{2pt}
\begin{tcolorbox}[enhanced,frame hidden,colback=abstractbg,arc=8pt,
left=4.5mm,right=4.5mm,top=3.5mm,bottom=3.5mm,boxsep=0pt,
before skip=0pt,after skip=0pt]
{\centering\sffamily\color{onethreeblue}\fontsize{11.5}{13}\selectfont Abstract\par}
\vspace{6pt}
{\fontsize{10}{12.4}\selectfont Local point-cloud attention must preserve meaningful geometric context across varying densities. Fixed-cardinality patches regularize computation, but cover less space in dense regions and reach farther in sparse ones. We propose FlexPT, a point transformer whose FlexBuckets fix stage-local spatial extents while allowing group lengths to follow occupancy. Axis-selective half shifts reconnect boundary neighbors, and complementary cubic and anisotropic partitions provide directional context. Exact routing packs intact buckets for variable-length softmax attention without global sorting or padding. LiteCPE encodes local geometry through a low-rank path, reducing total model parameters by $66.0\%$ relative to PTv3's xCPE-based backbone. FlexPT matches or outperforms PTv3 on seven semantic segmentation benchmarks and two additional 3D tasks. At $2.1$M points, FlexBucket construction is $31.6\times$ faster than PTv3-style serialization; on the fixed-density, batch-size-one benchmark, full-backbone latency and peak memory fall by $25.3\%$ and $24.2\%$. Speed depends on workload: FlexPT has $14.7\%$ lower latency than LitePT-S* on normal batch-size-four inputs, but higher latency on the $2.1$M-point, batch-size-one input. Density and point-cap studies quantify accuracy--cost trade-offs.\par}
\end{tcolorbox}
\vspace{6pt}
{\centering\fontsize{9}{11}\selectfont
\textcolor{onethreeblue}{\sffamily Code}\enspace
\url{https://github.com/Ben-Lau1/FlexPT}\par}
\vspace{8pt}
\noindent\begin{minipage}{\textwidth}
\centering
\includegraphics[width=.515\textwidth]{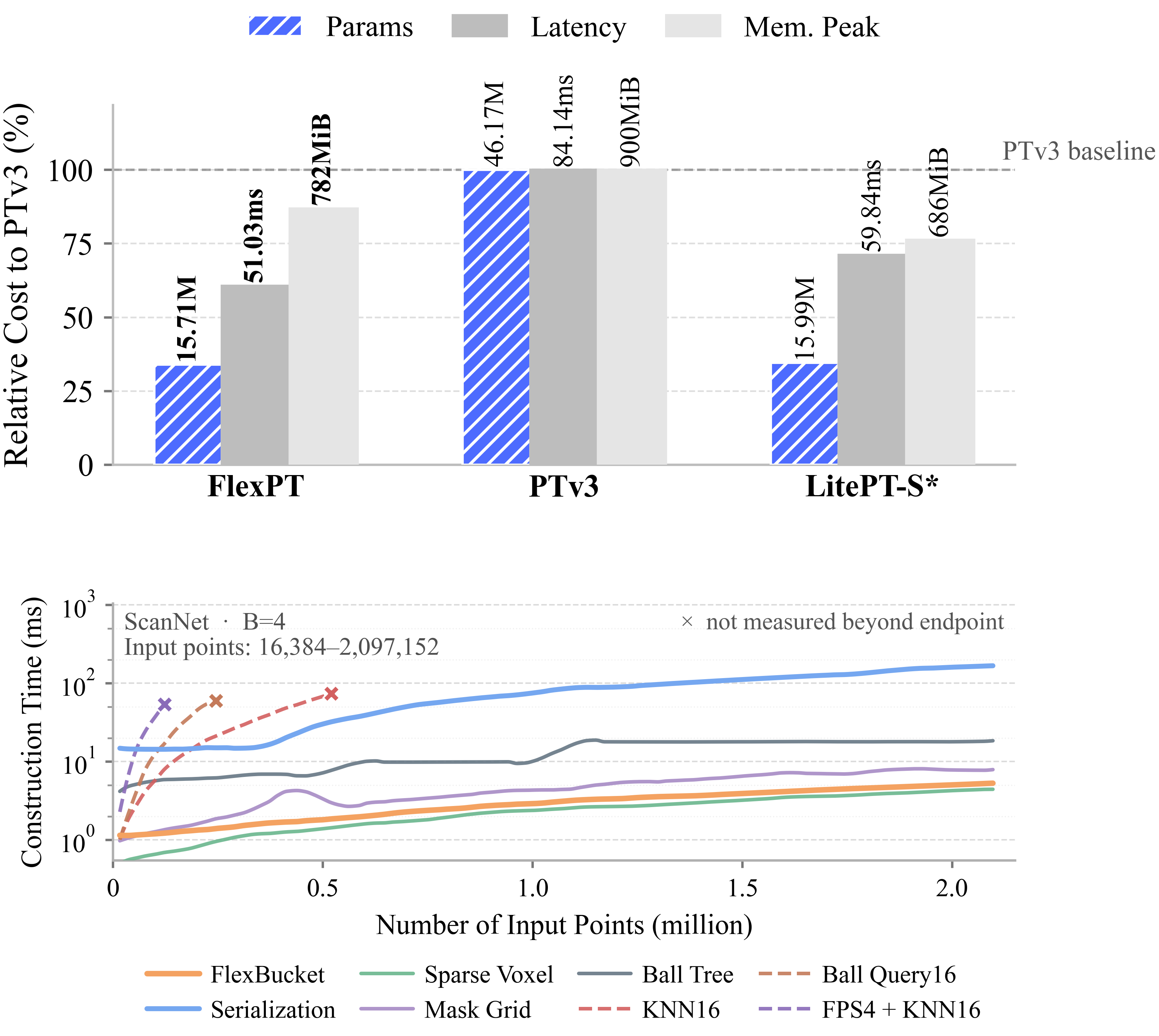}\hfill%
\includegraphics[width=.475\textwidth]{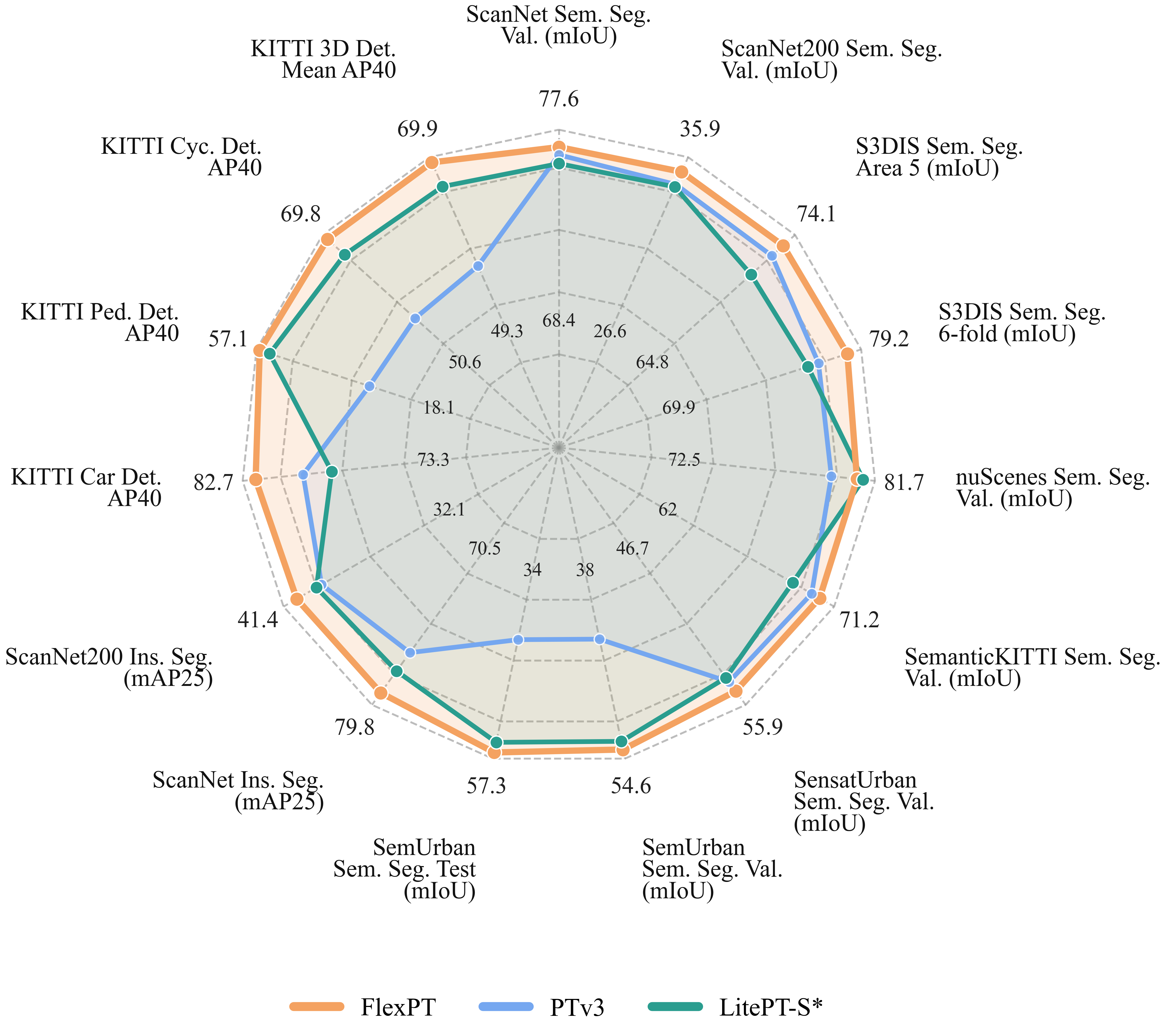}
\captionof{figure}{FlexPT as a general and scalable backbone. Right: downstream results for FlexPT, PTv3, and LitePT-S*. Left: normal-input ScanNet efficiency (top; batch size 4 and a $102{,}400$-point crop limit) and the main cross-method construction benchmark under ScanNet-like occupancy (bottom; batch size 4, $16{,}384$--$2{,}097{,}152$ points).}
\label{fig:flexpt-teaser}
\end{minipage}
\clearpage

\section{Introduction}

Point-cloud backbones process indoor rooms, driving sequences, and city-scale scans~\citep{dai2017scannet,caesar2020nuscenes,behley2019semantickitti,hu2021towards}, often with millions of points and widely varying densities. Global attention is impractical at this scale. Local grouping must therefore control token workload while preserving meaningful geometric support as density and input scale change.

Existing methods address this trade-off through metric queries, spatial partitions, or serialization~\citep{qi2017pointnet++,thomas2019kpconv,park2022fast,sun2022swformer,lai2022stratified,liu2023flatformer,wang2023octformer,wu2024point}. Metric queries preserve distance-based neighborhoods but require irregular search. Grids and windows preserve fixed spatial support while group length follows occupancy. Serialization instead linearizes points with locality-preserving codes and splits them into fixed-cardinality patches. This regularizes memory access but makes locality density-dependent: a patch may cover a small object part in dense regions or multiple structures in sparse regions. Thus, fixed cardinality stabilizes group length, whereas fixed extent stabilizes geometric scale.

This raises a key question: \textbf{can fixed-extent grouping improve both accuracy and efficiency in a hierarchical point cloud transformer?} Such a design must connect points across boundaries, process occupancy-dependent group lengths efficiently, and encode geometry with low parameter overhead. Existing shifted-window methods restore some connections but typically use one half-window shift and an unchanged window shape~\citep{sun2022swformer,yang2025swin3d}.

To this end, we develop \textbf{FlexPT} around fixed-extent FlexBuckets whose token counts follow local occupancy. Across neighboring blocks, axis-selective offsets and near-equal-volume shapes provide isotropic and directional context. Exact routing then maps each occupied bucket to one variable-length attention segment without global sorting or padding, reducing construction cost while preserving membership. Finally, because full-width xCPE becomes parameter-heavy as stages widen, LiteCPE provides local geometry through a low-rank positional path.

Matched ablations separate the effects of grouping, half shifts, complementary shapes, and LiteCPE. Seven semantic segmentation benchmarks and two additional 3D tasks test generalization. LiteCPE reduces total model parameters by $66.0\%$; FlexBucket routing speeds up construction by $31.6\times$ at $2.1$M points. The full backbone reduces PTv3 latency/memory by $25.3\%/24.2\%$ on the fixed-density, batch-size-one benchmark. Figure~\ref{fig:flexpt-teaser} summarizes accuracy and workload-specific efficiency.

Our main contributions are:
\begin{itemize}
    \item We introduce \textbf{FlexBucket}, a fixed-extent grouping rule with occupancy-adaptive group length. It preserves stable spatial support for local attention, while multiple axis-selective shifts and complementary shapes provide directional context across blocks.
    \item We build \textbf{FlexPT} by combining FlexBuckets with exact routing for efficient variable-length attention and low-rank LiteCPE for lightweight geometric encoding.
    \item We validate FlexPT across diverse 3D tasks and input scales from 16K to $2.1$M points, separating \textbf{LiteCPE's $66.0\%$ total-parameter reduction} from \textbf{FlexBucket routing's $31.6\times$ construction speedup} and the complete backbone's accuracy--latency trade-off.
\end{itemize}

\Needspace{9\baselineskip}
\section{Related Work}

\paragraph{Point Cloud Backbones.} Point cloud backbones must balance geometric fidelity against computational regularity. Sparse voxel networks reuse efficient convolutions, but voxelization quantizes continuous geometry~\citep{graham20183d,choy20194d}. Point-based networks work directly on the original coordinates and preserve finer geometry~\citep{qi2017pointnet,qi2017pointnet++}; their local operators, however, rely on irregular neighborhood search and indexed access~\citep{qi2017pointnet++,thomas2019kpconv}. Point transformers improve feature interaction through attention, but still depend on local grouping at scene scale~\citep{guo2021pct,zhao2021point,wu2022point,park2022fast,lai2022stratified,sun2022swformer,zhang2022patchformer,liu2023flatformer,wang2023octformer,robert2023efficient}. PTv3 adopts serialized patches, whereas LitePT replaces attention with lighter operators at high-resolution stages~\citep{wu2024point,yue2026litept}. These methods mainly optimize feature operators or stage allocation, leaving each group's spatial extent tied to point density. FlexPT instead makes fixed spatial extent a basic part of the backbone design.

\paragraph{Local Grouping.} Local grouping trades among metric neighborhoods, fixed spatial extent, and uniform group size. $k$NN and radius queries require irregular search, while superpoints add a clustering step~\citep{qi2017pointnet++,thomas2019kpconv,robert2023efficient,robert2024scalable}. Fixed-extent windows preserve spatial scale but yield variable group sizes. SWFormer pads windows grouped by size, whereas Swin3D alternates cubes with one common three-axis half shift~\citep{sun2022swformer,yang2025swin3d}. Flash3D uses fixed-capacity buckets, overflow reassignment, and a dedicated kernel, so membership depends on execution as well as geometry~\citep{chen2025flash3d}. FlatFormer and PTv3 form fixed-cardinality groups whose extent changes with density~\citep{chen2022efficient,liu2023flatformer,wu2024point}. ScatterFormer applies scattered linear attention to variable-length windows with cross-window interaction~\citep{he2024scatterformer}. DSVT alternates rotated sets, while ConDaFormer disassembles cubic windows into orthogonal planes~\citep{wang2023dsvt,duan2023condaformer}. FlexPT instead maps occupied buckets to exact softmax attention segments and varies axis-selective shifts and near-equal-volume shapes across blocks.

\paragraph{Geometric Encoding.} Attention has no intrinsic 3D coordinate system, so local groups require positional encoding to describe their internal geometry. Point Transformer variants inject relative coordinate offsets directly into attention~\citep{zhao2021point,wu2022point,lai2022stratified}, while contextual relative encoding maintains learned lookup tables for different coordinate axes~\citep{lai2022stratified,yang2025swin3d}. These methods capture detailed relations but add positional computation inside attention. LitePT's PointROPE has no learned parameters, yet still changes the attention formulation~\citep{su2024roformer,yue2026litept}. OctFormer and PTv3 instead propagate geometry through neighboring features before attention, leaving the attention kernel unchanged~\citep{chu2021conditional,wang2023octformer,wu2024point}; however, xCPE is a full-width sparse convolution whose parameter count grows quadratically with network width. FlexPT uses LiteCPE to encode geometry before attention, aggregating local context over occupied grid cells in a low-rank feature space to reduce positional-encoding cost.

\Needspace{9\baselineskip}
\section{Method}

\subsection{Overview}

Given a batched point cloud $\mathcal S=\{(\mathbf p_i,\mathbf x_i,b_i)\}_{i=1}^{N}$, where $\mathbf p_i$, $\mathbf x_i$, and $b_i$ denote coordinates, features, and sample IDs, FlexPT fixes the local spatial extent at each stage and lets group size vary with occupancy. A partition assigns each point to one group in $\mathcal B=\{\mathcal B_m\}_{m=1}^{M}$; both the number of groups and their sizes are determined by the input.

\begin{figure}[H]
\centering
\includegraphics[width=\textwidth]{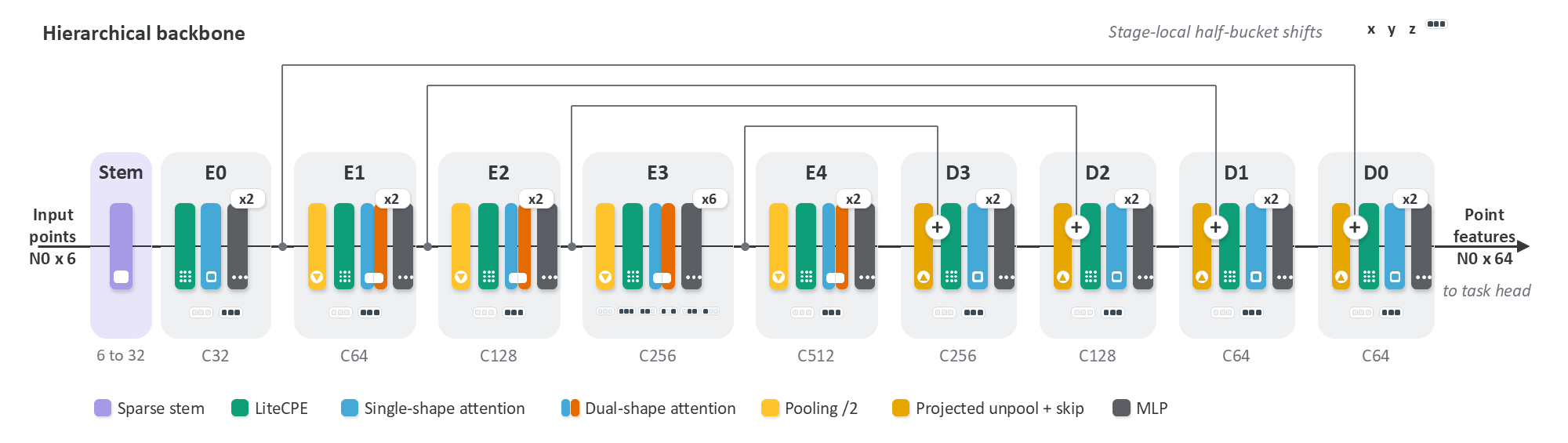}
\caption{Hierarchical FlexPT backbone with a sparse stem, five-stage encoder, and four-stage decoder. Dark cells in the $xyz$ masks mark half-bucket shifts; masks follow block order.}
\label{fig:flexpt-backbone}
\end{figure}

This choice creates three challenges: \textbf{efficient variable-size packing}, \textbf{cross-boundary and directional context}, and \textbf{relative-position encoding}. Exact routing, complementary partitions, and LiteCPE address them in order. Each FlexPT block applies LiteCPE, FlexBucket attention, and an MLP; FlexBucket pooling and gather-based unpooling form the hierarchical encoder--decoder in Figure~\ref{fig:flexpt-backbone}.

\subsection{Occupancy-Adaptive FlexBucket Attention}

A FlexBucket has fixed spatial extent, and its cardinality is determined by occupancy. Point order inside a bucket carries no meaning. Its shape and offset may vary across blocks (illustrated in Supplementary S8).

Let $\mathbf v_i$ be the stage-grid coordinate of point $i$ and $\Phi_{\mathbf h}(\mathbf u)=\lfloor\mathbf u\oslash\mathbf h\rfloor$. Partition $q$ in block $\ell$ uses shape $\mathbf h_{\ell q}$ and offset $\boldsymbol\delta_{\ell q}$; its batch-aware key and groups are
\[
\begin{array}{rl}
\mathbf c_{\ell q}(i)={}&
\Phi_{\mathbf h_{\ell q}}
\big(\mathbf v_i+\boldsymbol\delta_{\ell q}\big),\\[2pt]
\kappa_{\ell q}(i)={}&(b_i,\mathbf c_{\ell q}(i)),\\[2pt]
\mathcal B_u={}&\{i:\kappa_{\ell q}(i)=u\}.
\end{array}
\]
Shape and offset control partition geometry while $b_i$ isolates different samples. The nonempty sets $\{\mathcal B_u\}$ form a disjoint cover: geometry determines membership, and occupancy determines group size.

These groups have fixed spatial extent but different sizes. To execute them without padding, let $X=(\mathbf x_i)_{i=1}^{N}$, enumerate nonempty keys $u_1,\ldots,u_M$, set $n_j=|\mathcal B_{u_j}|$, and use permutation $\Pi$ and boundaries $\tau$ to make each group contiguous:
\[
\Pi X=[X_{\mathcal B_{u_1}};\cdots;X_{\mathcal B_{u_M}}],
\qquad
\tau_0=0,\quad \tau_j=\sum_{k=1}^{j}n_k.
\]
Both group order and within-group point order are arbitrary. With the shared QKV projection $T=XW_{QKV}$, FlexBucket attention becomes
\[
\mathrm{FB}_{\ell q}(X)=
\Pi^{-1}\mathrm{VAttn}(\Pi T;\tau)W_o,
\]
where $\mathrm{VAttn}$ applies variable-length FlashAttention independently to the intervals given by $\tau$~\citep{dao2022flashattention}. The inverse permutation returns every output to its original point.

Batch-aware exact routing uses Flash3D-based primitives~\citep{chen2025flash3d}. For each partition, we linearize batch-aware spatial keys, count points per dense address, compact occupied addresses by a prefix sum, and scan their counts to form $\tau$. An atomic scatter writes $\Pi$ and $\Pi^{-1}$, preserving membership despite arbitrary within-bucket order. The retained arrays use $2N+M+1$ indices; dense construction additionally depends on the addressable grid size (Supplementary S6). Reported timings use FlashAttention-2 v2.8.3 with packed QKV and \texttt{cu\_seqlens}. Per-bucket scaled dot-product attention implements the same operator on other backends; its performance is not measured here.

\subsection{Complementary FlexBucket Blocks}

Fixed extent stabilizes local scale but leaves hard boundaries and axial bias. FlexPT changes both boundary position and bucket shape across blocks. An axis mask $\mathbf s_\ell\in\{0,1\}^3$ gives the half-bucket offset $\boldsymbol\delta_{\ell q}=\mathbf s_\ell\odot\lfloor\mathbf h_{\ell q}/2\rfloor$. Cubic buckets provide an isotropic view and near-equal-volume anisotropic buckets provide directional views while keeping the bucket volume approximately unchanged.

We use two block types. A single-shape block sends all heads through the cubic partition. A dual-shape block sends half of the heads through the cube and half through an anisotropic partition, fusing the two views in one layer. Head assignment is fixed within the block; successive blocks swap the elongated axes and apply different half-shift masks.

The two branches share their QKV and output projections. Let $(\Pi_c,\tau^c)$ and $(\Pi_a,\tau^a)$ denote the cubic and anisotropic layouts, $\mathcal H_c$ and $\mathcal H_a$ the head index sets for the two partitions, $T=XW_{QKV}$, and $\mathrm{cat}_H$ head-wise concatenation. We first pack both head groups along the token axis and join their segment boundaries:
\[
\widehat T=[\Pi_cT_{\mathcal H_c};\Pi_aT_{\mathcal H_a}],
\qquad
\widehat\tau=[\tau^c;N+\tau^a_{1:}].
\]
The initial zero of $\tau^a$ is omitted after the offset by $N$. A single variable-length FlashAttention call can then process both branches as consecutive sets of independent buckets:
\[
\widehat Y=\mathrm{VAttn}(\widehat T;\widehat\tau),
\qquad
[\widehat Y^c;\widehat Y^a]=\widehat Y.
\]
We split the output at $N$, undo the two packing permutations, and concatenate the restored heads:
\[
\mathrm{DS}(X)=\mathrm{cat}_{H}
(\Pi_c^{-1}\widehat Y^c,\Pi_a^{-1}\widehat Y^a)W_o.
\]
The shared output projection fuses the restored heads. Across blocks, shifts reconnect boundary neighbors and shape changes add directional context.

\subsection{Lightweight Geometric Encoding}

Bucket membership carries no relative position. LiteCPE is a lightweight positional encoder over occupied grid cells, adding geometry before attention through a low-rank path independent of bucket cardinality. Let $C$ be the stage width and $R=\rho C$, where the stage-specific ratio $\rho\in\{0.25,0.5\}$. Let $c_i$ be the current-stage grid cell containing point $i$ and $\mathcal I_c$ its points; this cell grid is independent of the FlexBucket partition. LiteCPE projects to rank $R$ and averages a prototype for each occupied cell:
\[
\mathbf z_i=W_{\mathrm{in}}\mathrm{LN}(\mathbf x_i),
\qquad
\bar{\mathbf z}_c=\frac{1}{|\mathcal I_c|}
\sum_{i\in\mathcal I_c}\mathbf z_i.
\]
Only occupied cells are materialized. Their prototypes interact through a depthwise $K^3$ stencil: $\mathcal N_c$ contains the valid offsets around $c$, $\mathbf w_\delta$ is the learned kernel at offset $\delta$, and a two-layer network $\psi$ outputs one scalar gate for each of the $K^3$ stencil offsets:
\[
\mathbf g_c=\mathbf 1+\tanh\psi(\bar{\mathbf z}_c),\qquad
\mathbf s_c=\sum_{\delta\in\mathcal N_c}g_{c,\delta}
(\mathbf w_\delta\odot\bar{\mathbf z}_{c+\delta}).
\]
Here $\mathrm{LN}$ denotes LayerNorm. The final gate layer is zero-initialized, so all gates start at one. Let $\mathbf h$ denote the current-stage cell width. A fine-position branch records each token's normalized offset from the mean position of its parent cell as $\mathbf r_i=(\mathbf p_i-\bar{\mathbf p}_{c_i})\oslash\mathbf h$; its scalar weight is also zero-initialized. The point-level update is
\[
\mathrm{LiteCPE}(\mathbf x_i)=\mathbf x_i+
\mathcal D\!\left(
W_{\mathrm{out}}
\big(\mathbf s_{c_i}+\lambda_fW_f\mathbf r_i\big)
\right),
\]
where $\mathcal D$ denotes dropout and $\lambda_f$ is learned. Missing cells contribute zero, so computation scales with the number of occupied cells. With gate width $\nu$, the dominant parameter terms are
\[
P_{\mathrm{LiteCPE}}
=2CR+RK^3+\nu(R+K^3)+\mathcal O(C+R+K^3)
\]
where lower-order terms include biases, normalization, and the fine-position projection. We use $\nu=\max(8,R/4)$, $W_f\in\mathbb R^{R\times3}$, and $W_{\mathrm{out}}\in\mathbb R^{C\times R}$; stage-wise $K$ and $R$ are listed in Supplementary S6. PTv3 xCPE requires $28C^2+4C$ parameters per block~\citep{wu2024point}. LiteCPE uses $1.50$M versus $31.96$M positional-encoding parameters, a $95.3\%$ reduction within this component, corresponding to $66.0\%$ fewer total model parameters.

\subsection{Hierarchical FlexPT Backbone}

A FlexPT block applies LiteCPE, pre-normalization FlexBucket attention, and an MLP, each with a residual. We stack these blocks in a five-stage encoder and four-stage decoder U-Net~\citep{ronneberger2015u}; widths, depths, and head counts match PTv3, and a sparse stem outputs 32 channels. E1--E4 use dual-shape blocks for complementary context. E0 and the decoder use single-shape blocks to limit overhead in the high-resolution input stage and reconstruction path.

Each encoder transition forms FlexBucket pooling groups $\mathcal G_u$ from coarser parent anchors. Pooling uses the projected feature maximum, $\bar{\mathbf x}_u=\max_{i\in\mathcal G_u}W_p\mathbf x_i$, and mean coordinate, $\bar{\mathbf p}_u=|\mathcal G_u|^{-1}\sum_{i\in\mathcal G_u}\mathbf p_i$. The retained parent map $\pi$ gives exact gather-based unpooling, $\mathbf y_i=W_s\mathbf x_i^{\mathrm{skip}}+W_c\bar{\mathbf x}_{\pi(i)}$, without another neighborhood search.

\begin{samepage}
All stages use cubic width 20 in stage-local voxels: at $0.02$-m input resolution, E0--E4 span $0.4/0.8/1.6/3.2/6.4$ m. Half-shift masks restart $000,111,110,101,011,100,010,001$ at each stage, using the prefix required by its depth. Consecutive E1--E4 blocks swap the anisotropic X/Y dimensions; E0 and decoder blocks use cubes. Head assignment remains fixed. Supplementary S6 lists shapes and stage parameters. LiteCPE is the only learned positional encoder; attention uses neither RPE nor RoPE.
\par\end{samepage}

\Needspace{9\baselineskip}
\section{Experiments}

\subsection{Experimental Setup}

\paragraph{Implementation and Training.}
We implement FlexPT and all matched variants in Pointcept~\citep{pointcept2023} and train with AMP on four NVIDIA RTX 4090 GPUs. ScanNet and ScanNet200 use a $0.02$ m grid, $102{,}400$-point crops, a global batch size of 12, and AdamW for 800 epochs. Instance segmentation adds a PointGroup head~\citep{jiang2020pointgroup}. All matched variants share one training and evaluation pipeline. Unless noted otherwise, all results use the main FlexPT architecture described above.

\paragraph{Datasets and Metrics.}
We evaluate semantic segmentation on ScanNet~\citep{dai2017scannet}, ScanNet200~\citep{rozenberszki2022language}, S3DIS~\citep{armeni20163d}, nuScenes~\citep{caesar2020nuscenes}, SemanticKITTI~\citep{behley2019semantickitti}, SensatUrban~\citep{hu2021towards}, and SemanticUrban (SemUrban)~\citep{FANG2026132949}. Additional tasks are ScanNet/ScanNet200 instance segmentation and KITTI detection~\citep{geiger2012kitti}. Metrics are mIoU, mAP$_{25}$/mAP$_{50}$/mAP, and AP$_{R40}$, respectively. PTv3 tests serialized fixed-count grouping. LitePT uses lighter high-resolution operators and parameter-free PointROPE; its published S* configuration provides a similar-parameter comparison~\citep{wu2024point,yue2026litept}. Boldface marks our models (default D in the ablation); underlining marks column-best values, including ties. Supplementary S1--S8 provide experiments, protocols, and geometric illustrations.

\subsection{Ablation Studies}
Table~\ref{tab:core-ablation} isolates grouping and geometry with LiteCPE fixed. Replacing serialized patches by unshifted cubes reduces latency by $29.3\%$ but loses $2.4$ mIoU points (S/A). Half-bucket shifts recover $2.1$ points (A/B); adding dual shapes at E2 and then E1--E4 contributes $0.7$ and $0.5$ points, respectively (B/C/D). Thus, dual shapes add $1.2$ points over shifted cubes, and D exceeds S by $0.9$ points at $25.5\%$ lower latency.

LiteCPE accounts for the parameter reduction. Under serialization, replacing xCPE saves $66.0\%$ of parameters and $18.5\%$ of latency for a $0.2$-point drop (P/S). Within FlexPT, it adds $5.7$ points over no PE (E/D), and slightly exceeds xCPE with $66.0\%$ fewer parameters and $28.6\%$ lower latency (F/D). D improves on P by $0.7$ points while reducing latency by $39.4\%$. We use D as the default below.

\begin{table}[H]
\centering
\begin{minipage}{1\textwidth}
\centering
\tablefont
\renewcommand{\arraystretch}{1.15}
\setlength{\tabcolsep}{4pt}
\begin{adjustbox}{max width=\linewidth}
\begin{tabular*}{\linewidth}{@{\extracolsep{\fill}}cllllccc@{}}
\toprule
\textbf{ID} & \textbf{Local grouping} & \textbf{Boundary} & \textbf{Dual-shape} & \textbf{PE} & \textbf{mIoU} $\uparrow$ & \shortstack{\textbf{Params}\\\textbf{(M)} $\downarrow$} & \shortstack{\textbf{Latency}\\\textbf{(ms)} $\downarrow$} \\
\midrule
P & Serialization & order shift & -- & xCPE & 35.2 & 46.2 & 84.1 \\
S & Serialization & order shift & -- & LiteCPE & 35.0 & 15.7 & 68.5 \\
\midrule
A & Cube & fixed & -- & LiteCPE & 32.6 & 15.7 & \underline{48.4} \\
B & Cube & half-shift & -- & LiteCPE & 34.7 & 15.7 & 48.8 \\
C & Cube + aniso. & half-shift & E2 & LiteCPE & 35.4 & 15.7 & 49.5 \\
\textbf{D} & \textbf{Cube + aniso.} & \textbf{half-shift} & \textbf{E1--E4} & \textbf{LiteCPE} & \textbf{\underline{35.9}} & \textbf{15.7} & \textbf{51.0} \\
\midrule
E & Cube + aniso. & half-shift & E1--E4 & None & 30.2 & \underline{14.2} & 49.2 \\
F & Cube + aniso. & half-shift & E1--E4 & xCPE & 35.5 & 46.2 & 71.4 \\
\bottomrule
\end{tabular*}
\end{adjustbox}
\caption{Core design ablations on ScanNet200. Accuracy is validation mIoU; latency uses normal inference inputs with batch size 4 and a $102.4$K-point limit per sample. Boldface marks default D; underlining marks column-best values.}
\label{tab:core-ablation}
\end{minipage}
\end{table}

\paragraph{Density Robustness and Spatial Scale.}
D is less sensitive to thinning. We fix the trained S/D weights and evaluate identical retained ScanNet200 points, averaging three sampling seeds per reduced density. At $25\%$ retention, S/D score $25.03/29.52$ mIoU, widening D's lead from $0.90$ to $4.49$ points. Separate E0 group statistics show more stable spatial coverage and less sparse-region mixing (Supplementary S1). Fine-tuning across evaluated datasets selects $W=20$ stage-local voxels as the best common scale. With this checkpoint fixed, $W=16/20/24$ gives $35.42/35.90/35.65$ mIoU at $47.6/51.0/58.3$ ms (Supplementary S2).

\subsection{Efficiency and Input Scaling}
On normal inference inputs (ScanNet, batch size 4, $102.4$K-point limit per sample), FlexPT uses $66.0\%$ fewer parameters, reduces latency by $39.4\%$, and uses $13.2\%$ less peak memory than PTv3 (Figure~\ref{fig:flexpt-teaser}). Its latency is $14.7\%$ lower than LitePT-S*'s, while LitePT-S* uses $12.2\%$ less peak memory.

For construction scaling, $B=4$ inputs grow from $16{,}384$ to $2{,}097{,}152$ points. Both methods rebuild four partitions, timing GPU-resident coordinates through permutation and segment-boundary construction; gathering and attention are excluded. We report synchronized CUDA-event medians over three input geometries using FlexBucket's dense routing path.

Construction grows from $1.14$ to $5.29$ ms, versus $14.80$ to $167.35$ ms for serialization, a $31.6\times$ speedup at $2.1$M points (Figure~\ref{fig:flexpt-teaser}). This curve tiles scene points; Table~\ref{tab:input-scaling-stability} instead uses unique-voxel geometry, giving $6.377$ ms at fixed density. Sparse Voxel and Mask Grid cover the full range; KNN16, ball query16, and FPS4+KNN16 reach approximately $0.52$M, $0.25$M, and $0.12$M points.

\paragraph{Occupancy Sensitivity.}
Table~\ref{tab:input-scaling-stability} varies density and occupancy as well as spatial extent. Construction takes $5.023$--$6.377$ ms at $2.1$M points, with fitted exponents $0.595$--$0.699$ and repeat CV at most $2.26\%$. The attention-pair budget nevertheless rises to $6.59$B/$26.63$B for increasing density/clustered occupancy. Measuring the \emph{complete forward} on the clustered input gives $390.46$ ms and $6{,}899.87$ MiB peak allocated (RTX 4090, AMP, $B=4$, $2{,}097{,}152$ total points; pooled median latency and maximum memory over three geometry seeds with 30 runs each). Pooling leaves only $1{,}080$ E4 points in one seed; the decoder restores every input-point prediction. Across all datasets in our occupancy evaluation, the largest bucket has $2{,}717$ points, versus $6{,}067$ here; none of $84{,}566{,}637$ nonempty buckets reaches $4{,}096$ (Supplementary S3).

\begin{table}[H]
\centering
\begin{minipage}{1\textwidth}
\centering
\tablefont
\renewcommand{\arraystretch}{1.15}
\setlength{\tabcolsep}{4pt}
\begin{adjustbox}{max width=\linewidth}
\begin{tabular*}{\linewidth}{@{\extracolsep{\fill}}lrrrrr@{}}
\toprule
\textbf{Input regime} & \multicolumn{2}{c}{\textbf{Construction time (ms)} $\downarrow$} & \textbf{$\alpha$} & \shortstack{\textbf{CV (\%)}\\\textbf{repeat/geom.}} & \shortstack{\textbf{Peak memory (MiB)}\\\textbf{$\Delta$ vs. PTv3}} \\
\cmidrule(lr){2-3}
& \textbf{16K} & \textbf{2.1M [p10,p90]} & & & \\
\midrule
\shortstack[l]{Fixed density\\(expanding extent)} & 1.237 & \shortstack{6.377\\{}[4.719,8.170]} & 0.699 & 1.72/21.58 & \shortstack{619.94\\($-83.08\%$)} \\
\addlinespace[3pt]
\shortstack[l]{Fixed extent\\(increasing density)} & 1.255 & \shortstack{5.023\\{}[4.820,5.321]} & 0.595 & 2.26/3.66 & \shortstack{529.79\\($-85.54\%$)} \\
\addlinespace[3pt]
Clustered occupancy & 1.348 & \shortstack{6.189\\{}[6.128,6.262]} & 0.611 & 1.43/0.12 & \shortstack{537.92\\($-85.32\%$)} \\
\bottomrule
\end{tabular*}
\end{adjustbox}
\par\vspace{9pt}
\begin{tabular*}{\linewidth}{@{\extracolsep{\fill}}lrr@{}}
\toprule
\textbf{Input regime} & \shortstack{\textbf{Bucket size}\\\textbf{p99/max}} & \shortstack{\textbf{Attention pairs}\\\textbf{($10^9$)}} \\
\midrule
Fixed density (expanding extent) & 29/50 & 0.115 \\
Fixed extent (increasing density) & 1,630/2,048 & 6.59 \\
Clustered occupancy & 5,371.65/6,067 & 26.63 \\
\bottomrule
\end{tabular*}

\caption{Construction scaling under different occupancy regimes. FlexPT routing is measured on ScanNet-derived inputs; attention and feature movement are excluded.}
\label{tab:input-scaling-stability}
{\tablefont\raggedright Inputs contain one point per $0.02$-m voxel (batch size 4, bucket width (BW) 20, four views, and three geometry seeds). We fit $t(N)=aN^\alpha$ by least squares in log--log space over $262$K--$2.1$M points. CV denotes coefficient of variation; repeat/geometry CV measure repeated runs/source geometries. Brackets give CUDA-event p10/p90. PTv3 peaks at $3{,}664.07$ MiB.\par}
\end{minipage}
\end{table}

\paragraph{Point-Cap Trade-off.}
Retrained capped models reduce clustered-input cost at an accuracy cost. We recursively bisect oversized buckets at the longest-axis median until each group has at most $K$ points, retaining every point. Caps $K=256/128/64$ give $35.58/34.78/33.45$ mIoU versus $35.90$ uncapped. At $K=128$, clustered full-forward latency/memory fall by $18.40\%/21.00\%$ for a $1.12$-point loss; normal-input latency does not improve. We therefore retain uncapped context by default (Supplementary S2).

\subsection{End-to-End Input Scaling}
On the $B=1$ fixed-density inputs in Table~\ref{tab:end-to-end-scaling}, FlexPT reduces PTv3 latency by $3.6\%/26.9\%/25.3\%$ at $16$K/$524$K/$2.1$M points and peak memory by $24.2\%$ at $2.1$M. Unlike the normal $B=4$ inputs, LitePT-S* is faster here because it removes shallow high-resolution attention; FlexPT retains $0.8$ higher mIoU and $6.7\%$ lower memory. These measurements use a different batch size and occupancy regime from the clustered full-forward test above.

\begin{table}[H]
\centering
\begin{minipage}{1\textwidth}
\centering
\tablefont
\renewcommand{\arraystretch}{1.15}
\setlength{\tabcolsep}{4pt}
\begin{adjustbox}{max width=\linewidth}
\begin{tabular*}{\linewidth}{@{\extracolsep{\fill}}lcccccc@{}}
\toprule
\textbf{Method} & \textbf{Params (M)} $\downarrow$ & \shortstack{\textbf{ScanNet200 Val}\\\textbf{mIoU} $\uparrow$} & \multicolumn{3}{c}{\textbf{Forward latency (ms)} $\downarrow$} & \shortstack{\textbf{Peak memory} $\downarrow$\\\textbf{@ 2.1M (MiB)}} \\
\cmidrule(lr){4-6}
& & & \textbf{16K} & \textbf{524K} & \textbf{2.1M} & \\
\midrule
PTv3~\shortcite{wu2024point} & 46.2 & 35.2 & 52.25 & 504.73 & 1,957.00 & 19,810.0 \\
LitePT-S*~\shortcite{yue2026litept} & 16.0 & 35.1 & 45.79 & 282.40 & 1,104.07 & 16,093.8 \\
\textbf{FlexPT (ours)} & \textbf{\underline{15.7}} & \textbf{\underline{35.9}} & \textbf{50.39} & \textbf{368.85} & \textbf{1,461.71} & \textbf{15,011.5} \\
\textbf{FlexPT-LH + xCPE} & \textbf{17.1} & \textbf{35.0} & \textbf{\underline{37.37}} & \textbf{\underline{264.25}} & \textbf{\underline{1,053.13}} & \textbf{\underline{14,771.0}} \\
\bottomrule
\end{tabular*}
\end{adjustbox}
\caption{Full-backbone scaling on ScanNet-derived fixed-density inputs (one RTX 4090, batch size 1; peak memory at $2.1$M points). LH denotes the lightweight hierarchy. Boldface marks our variants; underlining marks column-best values, including ties.}
\label{tab:end-to-end-scaling}
\end{minipage}
\end{table}

\begin{figure}[H]
\centering
\includegraphics[width=0.76\textwidth]{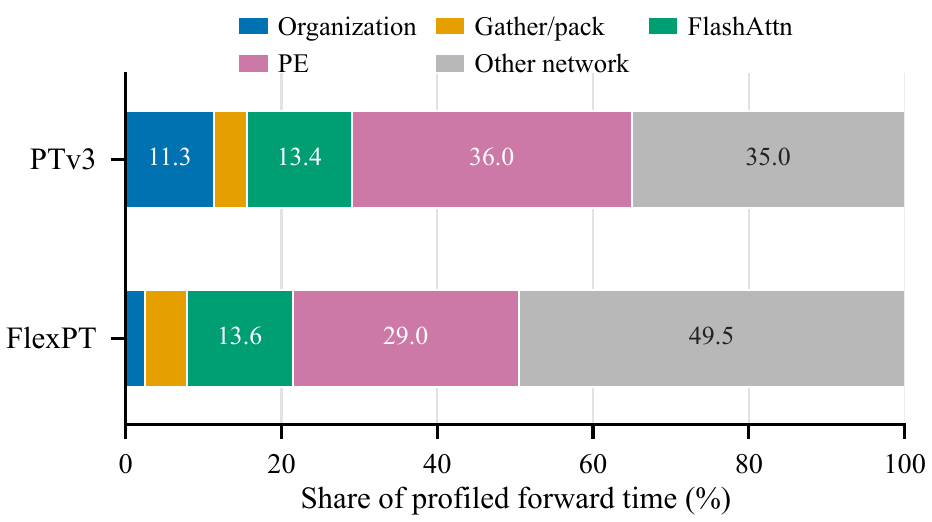}
\caption{Normalized forward-time composition at $2.1$M points. Organization denotes PTv3 serialization or FlexPT routing; PE denotes positional encoding.}
\label{fig:forward-component-breakdown}
\end{figure}

Figure~\ref{fig:forward-component-breakdown} profiles 8K-point tiles, whereas Table~\ref{tab:end-to-end-scaling} uses 4K tiles. PTv3/FlexPT attention takes $191.881/135.541$ ms and PE $514.775/290.023$ ms, reductions of $29.4\%/43.7\%$. Organization falls from $11.3\%$ to $2.4\%$ of profiled time, and feature layout takes $11.6\%$ less time. Supplementary S7 reports all absolute components and distinguishes their summed medians from complete-forward latency.

\paragraph{Lightweight Extension.}
FlexPT-LH + xCPE combines shallow xCPE with deeper LiteCPE. It has the lowest latency/memory in Table~\ref{tab:end-to-end-scaling}, but lower mIoU ($35.0$ versus $35.9$); D remains our downstream backbone.

\paragraph{Other Local-Attention Implementations.}
Our single-layer execution is faster on normal inference inputs, but slower under clustering. With FP16, RTX 4090, $B=4$, $C=64$, and four heads, ours/Flash3D/Swin3D take $1.56/11.71/\mathrm{OOM}$ ms for $409.6$K normal points and $26.21/6.74/\mathrm{OOM}$ ms for $2.1$M clustered points. Such occupancy was not observed in our real-data evaluation. The comparison includes indexing, rearrangement, attention, and order restoration (Supplementary S4).

\subsection{Backbone Generalization: Indoor Scenes}
FlexPT has comparable ScanNet accuracy to PTv3 and gains $0.7/0.7/1.5$ points on ScanNet200/S3DIS Area 5/S3DIS 6-fold (Table~\ref{tab:indoor-semantic}). It improves on four of six S3DIS areas. Six-fold mIoU pools class intersections/unions across areas before averaging over classes, yielding $79.16/77.70$ for D/PTv3; mAcc/allAcc margins are $+2.1/+0.8$ points (Table~\ref{tab:s3dis-sixfold-breakdown}). Figure~\ref{fig:qualitative-comparison} illustrates more coherent S3DIS predictions.

\begin{table}[H]
\centering
\begin{minipage}{.96\textwidth}
\centering
\tablefont
\renewcommand{\arraystretch}{1.15}
\setlength{\tabcolsep}{4pt}
\begin{adjustbox}{max width=\linewidth}
\begin{tabular*}{\linewidth}{@{\extracolsep{\fill}}lcccc@{}}
\toprule
\textbf{Method} &
\shortstack{\textbf{ScanNet}\\\textbf{Val}} &
\shortstack{\textbf{ScanNet200}\\\textbf{Val}} &
\shortstack{\textbf{S3DIS}\\\textbf{Area 5}} &
\shortstack{\textbf{S3DIS}\\\textbf{6-fold}} \\
\midrule
MinkUNet~\shortcite{choy20194d} & 72.2 & 25.0 & 65.4 & 65.4 \\
Stratified Trans.~\shortcite{lai2022stratified} & 74.3 & -- & 72.0 & -- \\
PointNeXt~\shortcite{qian2022pointnext} & 71.5 & -- & 70.5 & 74.9 \\
OctFormer~\shortcite{wang2023octformer} & 75.7 & 32.6 & -- & -- \\
PTv2~\shortcite{wu2022point} & 75.4 & 30.2 & 72.0 & 75.2 \\
PTv3~\shortcite{wu2024point} & 77.5 & 35.2 & 73.4 & 77.7 \\
LitePT-S*~\shortcite{yue2026litept} & 76.8 & 35.1 & 69.5 & 77.2 \\
\textbf{FlexPT (ours)} & \textbf{\underline{77.6}} & \textbf{\underline{35.9}} & \textbf{\underline{74.1}} & \textbf{\underline{79.2}} \\
\bottomrule
\end{tabular*}
\end{adjustbox}
\caption{Indoor semantic segmentation (mIoU, \%).}
\label{tab:indoor-semantic}
\end{minipage}
\end{table}

\begin{table}[H]
\centering
\begin{minipage}{1\textwidth}
\centering
\tablefont
\renewcommand{\arraystretch}{1.15}
\setlength{\tabcolsep}{4pt}
\begin{adjustbox}{max width=\linewidth}
\begin{tabular*}{\linewidth}{@{\extracolsep{\fill}}lccccccccc@{}}
\toprule
\textbf{Method} & \textbf{A1} & \textbf{A2} & \textbf{A3} & \textbf{A4} & \textbf{A5} & \textbf{A6} & \textbf{mIoU} & \textbf{mAcc} & \textbf{allAcc} \\
\midrule
PTv2 & 81.1 & 61.3 & 81.7 & 69.1 & 72.0 & 86.0 & 75.2 & 83.1 & 90.8 \\
PTv3 & 83.0 & 63.4 & \underline{86.7} & \underline{71.3} & 73.4 & 87.3 & 77.7 & 85.3 & 91.5 \\
LitePT-S* & 82.9 & 65.2 & 83.5 & 70.6 & 69.5 & 86.9 & 77.2 & 85.1 & 91.6 \\
\textbf{FlexPT (ours)} & \textbf{\underline{83.1}} & \textbf{\underline{65.3}} & \textbf{85.4} & \textbf{71.2} & \textbf{\underline{74.1}} & \textbf{\underline{88.0}} & \textbf{\underline{79.2}} & \textbf{\underline{87.4}} & \textbf{\underline{92.3}} \\
\bottomrule
\end{tabular*}
\end{adjustbox}
\caption{S3DIS 6-fold breakdown (\%). mIoU pools class intersections/unions across areas before averaging classes. mAcc/allAcc: mean-class/overall accuracy.}
\label{tab:s3dis-sixfold-breakdown}
\end{minipage}
\end{table}

\paragraph{Outdoor Scenes.}
FlexPT gains $1.3/0.4$ points over PTv3 on nuScenes/SemanticKITTI. Relative to LitePT-S*, it is $0.3$ lower on nuScenes but $1.5$ higher on SemanticKITTI, with gains of $0.8$ on SensatUrban and $0.7/1.2$ on SemanticUrban validation/test (Tables~\ref{tab:outdoor-semantic-driving}--\ref{tab:outdoor-semantic-airborne}). The SensatUrban visualization shows more coherent parking and road regions.

\begin{table}[H]
\centering
\begin{minipage}{.88\textwidth}
\centering
\tablefont
\renewcommand{\arraystretch}{1.15}
\setlength{\tabcolsep}{4pt}
\begin{adjustbox}{max width=\linewidth}
\begin{tabular*}{\linewidth}{@{\extracolsep{\fill}}lcc@{}}
\toprule
\textbf{Method} & \textbf{nuScenes Val} & \textbf{SemanticKITTI Val} \\
\midrule
MinkUNet~\shortcite{choy20194d} & 73.3 & 63.8 \\
SPVNAS~\shortcite{tang2020searching} & 77.4 & 64.7 \\
Cylinder3D~\shortcite{zhu2021cylindrical} & 76.1 & 64.3 \\
SphereFormer~\shortcite{lai2023spherical} & 78.4 & 67.8 \\
PTv2~\shortcite{wu2022point} & 80.2 & 70.3 \\
PTv3~\shortcite{wu2024point} & 80.4 & 70.8 \\
LitePT-S*~\shortcite{yue2026litept} & \underline{82.0} & 69.7 \\
\textbf{FlexPT (ours)} & \textbf{81.7} & \textbf{\underline{71.2}} \\
\bottomrule
\end{tabular*}
\end{adjustbox}
\caption{Driving-scene semantic segmentation (mIoU, \%).}
\label{tab:outdoor-semantic-driving}

\end{minipage}
\end{table}

\begin{table}[H]
\centering
\begin{minipage}{.88\textwidth}
\centering

\tablefont
\renewcommand{\arraystretch}{1.15}
\setlength{\tabcolsep}{4pt}
\begin{adjustbox}{max width=\linewidth}
\begin{tabular*}{\linewidth}{@{\extracolsep{\fill}}lccc@{}}
\toprule
\textbf{Method} & \textbf{SensatUrban} & \textbf{SemUrban Val} & \textbf{SemUrban Test} \\
\midrule
PTv3 & 55.6 & 44.7 & 43.6 \\
LitePT-S* & 55.1 & 53.9 & 56.1 \\
\textbf{FlexPT (ours)} & \textbf{\underline{55.9}} & \textbf{\underline{54.6}} & \textbf{\underline{57.3}} \\
\bottomrule
\end{tabular*}
\end{adjustbox}
\caption{City-scale semantic segmentation (mIoU, \%).}
\label{tab:outdoor-semantic-airborne}
\end{minipage}
\end{table}

\paragraph{Training Variance.}
Three independent training runs per model support gains on ScanNet200, S3DIS Area 5, SemanticKITTI, and SensatUrban (two-sided Welch $p<0.05$), with comparable ScanNet accuracy ($p=0.145$). ScanNet200 means are $35.18\pm0.06$ for PTv3 and $35.89\pm0.06$ for D (sample SD); these repeated-run estimates are separate from the original $35.90$ D checkpoint (Supplementary S5).

\subsection{Task Transfer}
\begin{figure}[H]
\centering
\includegraphics[width=0.68\textwidth]{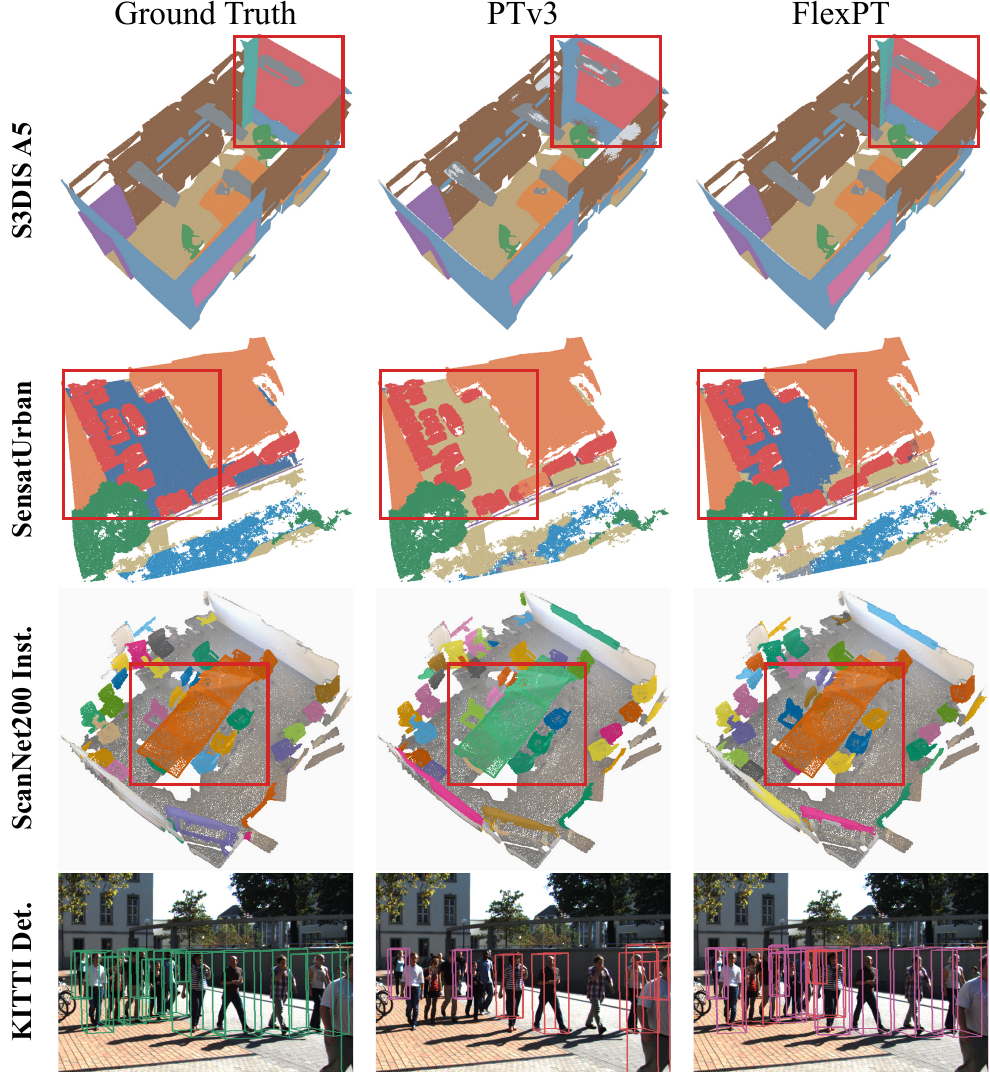}
\caption{Qualitative results on semantic segmentation, instance segmentation, and 3D detection. Columns show ground truth, PTv3, and FlexPT; red boxes mark segmentation differences.}
\label{fig:qualitative-comparison}
\end{figure}

With the same PointGroup head, FlexPT improves ScanNet mAP$_{25}$/mAP$_{50}$/mAP over PTv3 by $2.3/3.7/2.1$ points; gains on ScanNet200 are $1.3/2.2/2.0$ (Table~\ref{tab:indoor-instance}). For KITTI, we replace only the PV-RCNN backbone while retaining its head and protocol. Mean moderate AP$_{R40}$ reaches $69.9$, versus $57.8$ for PTv3 and $67.2$ for LitePT-S* (Table~\ref{tab:kitti-detection}). Figure~\ref{fig:qualitative-comparison} shows more complete instances and fewer missed pedestrians.

\begin{table}[H]
\centering
\begin{minipage}{.84\textwidth}
\centering
\tablefont
\renewcommand{\arraystretch}{1.15}
\setlength{\tabcolsep}{4pt}
\begin{adjustbox}{max width=\linewidth}
\begin{tabular*}{\linewidth}{@{\extracolsep{\fill}}lcc@{}}
\toprule
\textbf{Method} & \textbf{ScanNet Val} & \textbf{ScanNet200 Val} \\
\midrule
MinkUNet~\shortcite{choy20194d} & 72.8/56.9/36.0 & 32.2/24.5/15.8 \\
PTv2~\shortcite{wu2022point} & 76.3/60.0/38.3 & 39.6/31.9/21.4 \\
PTv3~\shortcite{wu2024point} & 77.5/61.7/40.9 & 40.1/33.2/23.1 \\
LitePT-S*~\shortcite{yue2026litept} & 78.5/64.9/41.7 & 40.3/33.1/22.2 \\
\textbf{FlexPT (ours)} & \textbf{\underline{79.8/65.4/43.0}} & \textbf{\underline{41.4/35.4/25.1}} \\
\bottomrule
\end{tabular*}
\end{adjustbox}
\caption{Indoor instance segmentation: mAP$_{25}$/mAP$_{50}$/mAP.}
\label{tab:indoor-instance}
\end{minipage}
\end{table}

\begin{table}[H]
\centering
\begin{minipage}{.78\textwidth}
\centering
\tablefont
\renewcommand{\arraystretch}{1.15}
\setlength{\tabcolsep}{4pt}
\begin{adjustbox}{max width=\linewidth}
\begin{tabular*}{\linewidth}{@{\extracolsep{\fill}}lcccc@{}}
\toprule
\textbf{Method} & \textbf{Car} & \textbf{Ped.} & \textbf{Cyc.} & \textbf{Mean} \\
\midrule
PV-RCNN~\shortcite{shi2020pvrcnn} & \underline{82.7} & 56.3 & \underline{70.5} & 69.8 \\
PTv3~\shortcite{wu2024point} & 80.5 & 34.5 & 58.5 & 57.8 \\
LitePT-S*~\shortcite{yue2026litept} & 79.0 & 55.1 & 67.6 & 67.2 \\
\textbf{FlexPT (ours)} & \textbf{\underline{82.7}} & \textbf{\underline{57.1}} & \textbf{69.8} & \textbf{\underline{69.9}} \\
\bottomrule
\end{tabular*}
\end{adjustbox}
\caption{KITTI 3D detection (Moderate AP$_{R40}$, \%); mean over three classes.}
\label{tab:kitti-detection}
\end{minipage}
\end{table}

\section{Conclusion}

We presented FlexPT, a point cloud backbone that uses fixed-extent, variable-size groups as its local interaction unit. FlexBucket separates geometric support from point count; complementary partitions reconnect boundary regions, LiteCPE provides low-rank geometric encoding, and exact routing maps each occupied group directly to variable-length attention.

Across seven semantic segmentation benchmarks and two additional tasks, FlexPT matches or improves on PTv3 while LiteCPE reduces total parameters by $66.0\%$. At $2.1$M fixed-density points, backbone latency/memory fall by $25.3\%/24.2\%$; speed depends on workload. Thinning supports density robustness; occupancy measurements and retrained caps quantify the cost of complete context. Caps reduce clustered-input cost but lower accuracy.


\bibliographystyle{assets/plainnat}
\bibliography{references}

@inproceedings{wu2024point,
  title     = {Point Transformer V3: Simpler, Faster, Stronger},
  author    = {Wu, Xiaoyang and Jiang, Li and Wang, Peng-Shuai and Liu, Zhijian and Liu, Xihui and Qiao, Yu and Ouyang, Wanli and He, Tong and Zhao, Hengshuang},
  booktitle = {IEEE/CVF Conference on Computer Vision and Pattern Recognition (CVPR)},
  year      = {2024}
}

@inproceedings{yue2026litept,
  title         = {LitePT: Lighter Yet Stronger Point Transformer},
  author        = {Yue, Yuanwen and Robert, Damien and Wang, Jianyuan and Hong, Sunghwan and Wegner, Jan Dirk and Rupprecht, Christian and Schindler, Konrad},
  booktitle     = {IEEE/CVF Conference on Computer Vision and Pattern Recognition (CVPR)},
  year          = {2026}
}

@inproceedings{dao2022flashattention,
  title     = {FlashAttention: Fast and Memory-Efficient Exact Attention with {IO}-Awareness},
  author    = {Dao, Tri and Fu, Daniel Y. and Ermon, Stefano and Rudra, Atri and R{\'e}, Christopher},
  booktitle = {Advances in Neural Information Processing Systems (NeurIPS)},
  year      = {2022}
}

@inproceedings{sun2022swformer,
  title     = {{SWFormer}: Sparse Window Transformer for 3D Object Detection in Point Clouds},
  author    = {Sun, Pei and Tan, Mingxing and Wang, Weiyue and Liu, Chenxi and Xia, Fei and Leng, Zhaoqi and Anguelov, Dragomir},
  booktitle = {European Conference on Computer Vision (ECCV)},
  year      = {2022}
}

@inproceedings{chen2025flash3d,
  title     = {{Flash3D}: Super-Scaling Point Transformers through Joint Hardware-Geometry Locality},
  author    = {Chen, Liyan and Meyer, Gregory P. and Zhang, Zaiwei and Wolff, Eric M. and Vernaza, Paul},
  booktitle = {IEEE/CVF Conference on Computer Vision and Pattern Recognition (CVPR)},
  year      = {2025}
}

@inproceedings{graham20183d,
  author    = {Graham, Benjamin and Engelcke, Martin and van der Maaten, Laurens},
  title     = {{3D} Semantic Segmentation with Submanifold Sparse Convolutional Networks},
  booktitle = {IEEE/CVF Conference on Computer Vision and Pattern Recognition (CVPR)},
  year      = {2018}
}

@inproceedings{choy20194d,
  author    = {Choy, Christopher and Gwak, JunYoung and Savarese, Silvio},
  title     = {{4D} Spatio-Temporal ConvNets: Minkowski Convolutional Neural Networks},
  booktitle = {IEEE/CVF Conference on Computer Vision and Pattern Recognition (CVPR)},
  year      = {2019}
}

@inproceedings{tang2020searching,
  author    = {Tang, Haotian and Liu, Zhijian and Zhao, Shengyu and Lin, Yujun and Lin, Ji and Wang, Hanrui and Han, Song},
  title     = {Searching Efficient {3D} Architectures with Sparse Point-Voxel Convolution},
  booktitle = {European Conference on Computer Vision (ECCV)},
  year      = {2020}
}

@inproceedings{qi2017pointnet,
  author    = {Qi, Charles R. and Su, Hao and Mo, Kaichun and Guibas, Leonidas J.},
  title     = {{PointNet}: Deep Learning on Point Sets for {3D} Classification and Segmentation},
  booktitle = {IEEE/CVF Conference on Computer Vision and Pattern Recognition (CVPR)},
  year      = {2017}
}

@inproceedings{qi2017pointnet++,
  author    = {Qi, Charles Ruizhongtai and Yi, Li and Su, Hao and Guibas, Leonidas J.},
  title     = {{PointNet++}: Deep Hierarchical Feature Learning on Point Sets in a Metric Space},
  booktitle = {Advances in Neural Information Processing Systems (NeurIPS)},
  year      = {2017}
}

@inproceedings{qian2022pointnext,
  author    = {Qian, Guocheng and Li, Yuchen and Peng, Houwen and Mai, Jinjie and Hammoud, Hasan and Elhoseiny, Mohamed and Ghanem, Bernard},
  title     = {{PointNeXt}: Revisiting {PointNet++} with Improved Training and Scaling Strategies},
  booktitle = {Advances in Neural Information Processing Systems (NeurIPS)},
  year      = {2022}
}

@inproceedings{thomas2019kpconv,
  author    = {Thomas, Hugues and Qi, Charles R. and Deschaud, Jean-Emmanuel and Marcotegui, Beatriz and Goulette, Fran{\c{c}}ois and Guibas, Leonidas J.},
  title     = {{KPConv}: Flexible and Deformable Convolution for Point Clouds},
  booktitle = {International Conference on Computer Vision (ICCV)},
  year      = {2019}
}

@article{guo2021pct,
  author  = {Guo, Meng-Hao and Cai, Jun-Xiong and Liu, Zheng-Ning and Mu, Tai-Jiang and Martin, Ralph R. and Hu, Shi-Min},
  title   = {{PCT}: Point Cloud Transformer},
  journal = {Computational Visual Media},
  year    = {2021}
}

@inproceedings{zhao2021point,
  author    = {Zhao, Hengshuang and Jiang, Li and Jia, Jiaya and Torr, Philip H. S. and Koltun, Vladlen},
  title     = {Point Transformer},
  booktitle = {International Conference on Computer Vision (ICCV)},
  year      = {2021}
}

@inproceedings{wu2022point,
  author    = {Wu, Xiaoyang and Lao, Yixing and Jiang, Li and Liu, Xihui and Zhao, Hengshuang},
  title     = {Point Transformer {V2}: Grouped Vector Attention and Partition-Based Pooling},
  booktitle = {Advances in Neural Information Processing Systems (NeurIPS)},
  year      = {2022}
}

@inproceedings{park2022fast,
  author    = {Park, Chunghyun and Jeong, Yoonwoo and Cho, Minsu and Park, Jaesik},
  title     = {Fast Point Transformer},
  booktitle = {IEEE/CVF Conference on Computer Vision and Pattern Recognition (CVPR)},
  year      = {2022}
}

@inproceedings{lai2022stratified,
  author    = {Lai, Xin and Liu, Jianhui and Jiang, Li and Wang, Liwei and Zhao, Hengshuang and Liu, Shu and Qi, Xiaojuan and Jia, Jiaya},
  title     = {Stratified Transformer for {3D} Point Cloud Segmentation},
  booktitle = {IEEE/CVF Conference on Computer Vision and Pattern Recognition (CVPR)},
  year      = {2022}
}

@article{yang2025swin3d,
  author  = {Yang, Yu-Qi and Guo, Yu-Xiao and Xiong, Jian-Yu and Liu, Yang and Pan, Hao and Wang, Peng-Shuai and Tong, Xin and Guo, Baining},
  title   = {{Swin3D}: A Pretrained Transformer Backbone for {3D} Indoor Scene Understanding},
  journal = {Computational Visual Media},
  volume  = {11},
  number  = {1},
  pages   = {83--101},
  year    = {2025},
  doi     = {10.26599/cvm.2025.9450383}
}

@article{wang2023octformer,
  author  = {Wang, Peng-Shuai},
  title   = {{OctFormer}: Octree-based Transformers for {3D} Point Clouds},
  journal = {ACM Transactions on Graphics (TOG)},
  volume  = {42},
  number  = {4},
  pages   = {1--11},
  year    = {2023},
  doi     = {10.1145/3592131}
}

@inproceedings{robert2023efficient,
  author    = {Robert, Damien and Raguet, Hugo and Landrieu, Loic},
  title     = {Efficient {3D} Semantic Segmentation with Superpoint Transformer},
  booktitle = {International Conference on Computer Vision (ICCV)},
  year      = {2023}
}

@inproceedings{zhang2022patchformer,
  author    = {Zhang, Cheng and Wan, Haocheng and Shen, Xinyi and Wu, Zizhao},
  title     = {{PatchFormer}: An Efficient Point Transformer with Patch Attention},
  booktitle = {IEEE/CVF Conference on Computer Vision and Pattern Recognition (CVPR)},
  year      = {2022}
}

@inproceedings{liu2023flatformer,
  author    = {Liu, Zhijian and Yang, Xinyu and Tang, Haotian and Yang, Shang and Han, Song},
  title     = {{FlatFormer}: Flattened Window Attention for Efficient Point Cloud Transformer},
  booktitle = {IEEE/CVF Conference on Computer Vision and Pattern Recognition (CVPR)},
  year      = {2023}
}

@inproceedings{chen2022efficient,
  author    = {Chen, Wanli and Zhu, Xinge and Chen, Guojin and Yu, Bei},
  title     = {Efficient Point Cloud Analysis Using Hilbert Curve},
  booktitle = {European Conference on Computer Vision (ECCV)},
  year      = {2022}
}

@inproceedings{robert2024scalable,
  author    = {Robert, Damien and Raguet, Hugo and Landrieu, Loic},
  title     = {Scalable {3D} Panoptic Segmentation as Superpoint Graph Clustering},
  booktitle = {International Conference on 3D Vision (3DV)},
  year      = {2024}
}

@inproceedings{chu2021conditional,
  author    = {Chu, Xiangxiang and Tian, Zhi and Zhang, Bo and Wang, Xinlong and Shen, Chunhua},
  title     = {Conditional Positional Encodings for Vision Transformers},
  booktitle = {International Conference on Learning Representations (ICLR)},
  year      = {2023}
}

@article{su2024roformer,
  author  = {Su, Jianlin and Ahmed, Murtadha and Lu, Yu and Pan, Shengfeng and Bo, Wen and Liu, Yunfeng},
  title   = {{RoFormer}: Enhanced Transformer with Rotary Position Embedding},
  journal = {Neurocomputing},
  volume  = {568},
  pages   = {127063},
  year    = {2024},
  doi     = {10.1016/j.neucom.2023.127063}
}

@inproceedings{duan2023condaformer,
  author    = {Duan, Lunhao and Zhao, Shanshan and Xue, Nan and Gong, Mingming and Xia, Gui-Song and Tao, Dacheng},
  title     = {{ConDaFormer}: Disassembled Transformer with Local Structure Enhancement for {3D} Point Cloud Understanding},
  booktitle = {Advances in Neural Information Processing Systems (NeurIPS)},
  year      = {2023}
}

@inproceedings{shi2020pvrcnn,
  author    = {Shi, Shaoshuai and Guo, Chaoxu and Jiang, Li and Wang, Zhe and Shi, Jianping and Wang, Xiaogang and Li, Hongsheng},
  title     = {{PV-RCNN}: Point-Voxel Feature Set Abstraction for {3D} Object Detection},
  booktitle = {IEEE/CVF Conference on Computer Vision and Pattern Recognition (CVPR)},
  year      = {2020}
}

@inproceedings{zhu2021cylindrical,
  author    = {Zhu, Xinge and Zhou, Hui and Wang, Tai and Hong, Fangzhou and Ma, Yuexin and Li, Wei and Li, Hongsheng and Lin, Dahua},
  title     = {Cylindrical and Asymmetrical {3D} Convolution Networks for {LiDAR} Segmentation},
  booktitle = {IEEE/CVF Conference on Computer Vision and Pattern Recognition (CVPR)},
  year      = {2021}
}

@inproceedings{lai2023spherical,
  author    = {Lai, Xin and Chen, Yukang and Lu, Fanbin and Liu, Jianhui and Jia, Jiaya},
  title     = {Spherical Transformer for {LiDAR}-Based {3D} Recognition},
  booktitle = {IEEE/CVF Conference on Computer Vision and Pattern Recognition (CVPR)},
  year      = {2023}
}

@inproceedings{dai2017scannet,
  author    = {Dai, Angela and Chang, Angel X. and Savva, Manolis and Halber, Maciej and Funkhouser, Thomas and Nie{\ss}ner, Matthias},
  title     = {{ScanNet}: Richly-Annotated {3D} Reconstructions of Indoor Scenes},
  booktitle = {IEEE/CVF Conference on Computer Vision and Pattern Recognition (CVPR)},
  pages     = {5828--5839},
  year      = {2017}
}

@inproceedings{rozenberszki2022language,
  author    = {Rozenberszki, David and Litany, Or and Dai, Angela},
  title     = {Language-Grounded Indoor {3D} Semantic Segmentation in the Wild},
  booktitle = {European Conference on Computer Vision (ECCV)},
  year      = {2022}
}

@inproceedings{armeni20163d,
  author    = {Armeni, Iro and Sener, Ozan and Zamir, Amir R. and Jiang, Helen and Brilakis, Ioannis and Fischer, Martin and Savarese, Silvio},
  title     = {{3D} Semantic Parsing of Large-Scale Indoor Spaces},
  booktitle = {IEEE/CVF Conference on Computer Vision and Pattern Recognition (CVPR)},
  pages     = {1534--1543},
  year      = {2016}
}

@inproceedings{caesar2020nuscenes,
  author    = {Caesar, Holger and Bankiti, Varun and Lang, Alex H. and Vora, Sourabh and Liong, Venice Erin and Xu, Qiang and Krishnan, Anush and Pan, Yu and Baldan, Giancarlo and Beijbom, Oscar},
  title     = {{nuScenes}: A Multimodal Dataset for Autonomous Driving},
  booktitle = {IEEE/CVF Conference on Computer Vision and Pattern Recognition (CVPR)},
  pages     = {11621--11631},
  year      = {2020}
}

@inproceedings{behley2019semantickitti,
  author    = {Behley, Jens and Garbade, Martin and Milioto, Andres and Quenzel, Jan and Behnke, Sven and Stachniss, Cyrill and Gall, Juergen},
  title     = {{SemanticKITTI}: A Dataset for Semantic Scene Understanding of {LiDAR} Sequences},
  booktitle = {IEEE/CVF International Conference on Computer Vision (ICCV)},
  pages     = {9297--9307},
  year      = {2019}
}

@inproceedings{hu2021towards,
  author    = {Hu, Qingyong and Yang, Bo and Khalid, Sheikh and Xiao, Wen and Trigoni, Niki and Markham, Andrew},
  title     = {Towards Semantic Segmentation of Urban-Scale {3D} Point Clouds: A Dataset, Benchmarks and Challenges},
  booktitle = {IEEE/CVF Conference on Computer Vision and Pattern Recognition (CVPR)},
  pages     = {4977--4987},
  year      = {2021}
}

@article{FANG2026132949,
  author  = {Fang, Yuan and Zhu, Qinfeng and Cai, Yuanzhi and Fan, Lei},
  title   = {Towards Accurate Urban Scene Understanding using Point Clouds: The {SemanticUrban} Dataset},
  journal = {Expert Systems with Applications},
  pages   = {132949},
  year    = {2026},
  issn    = {0957-4174},
  doi     = {10.1016/j.eswa.2026.132949}
}

@inproceedings{geiger2012kitti,
  author    = {Geiger, Andreas and Lenz, Philip and Urtasun, Raquel},
  title     = {Are We Ready for Autonomous Driving? The {KITTI} Vision Benchmark Suite},
  booktitle = {IEEE/CVF Conference on Computer Vision and Pattern Recognition (CVPR)},
  pages     = {3354--3361},
  year      = {2012}
}

@inproceedings{jiang2020pointgroup,
  author    = {Jiang, Li and Zhao, Hengshuang and Shi, Shaoshuai and Liu, Shu and Fu, Chi-Wing and Jia, Jiaya},
  title     = {{PointGroup}: Dual-Set Point Grouping for {3D} Instance Segmentation},
  booktitle = {IEEE/CVF Conference on Computer Vision and Pattern Recognition (CVPR)},
  pages     = {4867--4876},
  year      = {2020}
}

@misc{pointcept2023,
  author       = {{Pointcept Contributors}},
  title        = {{Pointcept}: A Codebase for Point Cloud Perception Research},
  howpublished = {\url{https://github.com/Pointcept/Pointcept}},
  year         = {2023}
}

@inproceedings{ronneberger2015u,
  author    = {Ronneberger, Olaf and Fischer, Philipp and Brox, Thomas},
  title     = {{U-Net}: Convolutional Networks for Biomedical Image Segmentation},
  booktitle = {Medical Image Computing and Computer-Assisted Intervention (MICCAI)},
  pages     = {234--241},
  year      = {2015}
}

@inproceedings{he2024scatterformer,
  title = {{ScatterFormer}: Efficient Voxel Transformer with Scattered Linear Attention},
  author = {He, Chenhang and Li, Ruihuang and Zhang, Guowen and Zhang, Lei},
  booktitle = {European Conference on Computer Vision},
  year = {2024},
  url = {https://www.ecva.net/papers/eccv_2024/papers_ECCV/html/4159_ECCV_2024_paper.php}
}

@inproceedings{wang2023dsvt,
  title={{DSVT}: Dynamic Sparse Voxel Transformer With Rotated Sets},
  author={Wang, Haiyang and Shi, Chen and Shi, Shaoshuai and Lei, Meng and Wang, Sen and He, Di and Schiele, Bernt and Wang, Liwei},
  booktitle={IEEE/CVF Conference on Computer Vision and Pattern Recognition (CVPR)},
  pages={13520--13529},
  year={2023}
}

\clearpage
\setcounter{table}{0}
\setcounter{figure}{0}
\setcounter{equation}{0}
\renewcommand{\thetable}{S\arabic{table}}
\renewcommand{\thefigure}{S\arabic{figure}}
\renewcommand{\theequation}{S\arabic{equation}}
\renewcommand{\theHtable}{supp.\arabic{table}}
\renewcommand{\theHfigure}{supp.\arabic{figure}}
\renewcommand{\theHequation}{supp.\arabic{equation}}
\setcounter{secnumdepth}{0}
\suppressfloats[t]

\begin{center}
{\Large\sffamily\color{onethreeblue}Supplementary Material}
\end{center}
\vspace{4pt}

This supplement details density robustness, context controls, occupancy, complete-forward cost, other local-attention implementations, training variance, and geometric illustrations. D is the uncapped FlexPT model; S uses serialization with LiteCPE (both 15.7M parameters). Capped models are retrained; thinning and width sweeps use fixed trained weights. Training variance uses independent runs. Accuracy differences are in mIoU percentage points.

\section{S1. Density Robustness and Group Geometry}
\label{sec:supp-density}

\paragraph{Thinning with fixed weights.}
D retains more accuracy as inputs become sparse. We fix the trained S and D weights and thin ScanNet200 validation inputs to 75\%, 50\%, and 25\% of their points. The two models receive identical retained point sets and are scored only on those same retained points. Each reduced density uses three sampling seeds; these are sampling repetitions, not additional training runs. Table~\ref{tab:supp-thinning} reports the means and sample standard deviations. At 25\% retention, D's lead over S grows to 4.49 points, compared with 0.90 on the full input.

\begin{table}[H]
\centering
\begin{minipage}{.80\textwidth}
\centering
\tablefont
\renewcommand{\arraystretch}{1.15}
\begin{adjustbox}{max width=\linewidth}
\begin{tabular*}{\linewidth}{@{\extracolsep{\fill}}lrrr@{}}
\toprule
Retained & S mIoU & D mIoU & D$-$S \\
\midrule
100\% & 35.00 & 35.90 & 0.90 \\
75\% & $33.57\pm0.06$ & $35.09\pm0.04$ & 1.52 \\
50\% & $30.79\pm0.07$ & $33.42\pm0.04$ & 2.63 \\
25\% & $25.03\pm0.08$ & $29.52\pm0.06$ & 4.49 \\
\bottomrule
\end{tabular*}
\end{adjustbox}
\caption{ScanNet200 validation accuracy under thinning. Reduced-density entries are mean$\pm$sample SD over three sampling seeds. The 100\% row is the original full-input reference.}
\label{tab:supp-thinning}
\end{minipage}
\end{table}

\paragraph{Spatial coverage.}
Separate E0 measurements help explain the density result. On ScanNet200 validation inputs, we use radius-$0.2$-m neighborhoods to identify the densest and sparsest 20\% of regions. The mean occupied-point bounding-box diagonal is $0.18/0.94$ m for S in the dense/sparse regions, versus $0.46/0.38$ m for D (Table~\ref{tab:supp-coverage}). These are observed group spans, not the nominal window diagonal. D expands dense-region coverage and limits the reach of sparse groups.

\begin{table}[H]
\centering
\begin{minipage}{.67\textwidth}
\centering
\tablefont
\renewcommand{\arraystretch}{1.15}
\begin{adjustbox}{max width=\linewidth}
\begin{tabular*}{\linewidth}{@{\extracolsep{\fill}}lrr@{}}
\toprule
Region & S diagonal (m) & D diagonal (m) \\
\midrule
Densest 20\% & 0.18 & 0.46 \\
Sparsest 20\% & 0.94 & 0.38 \\
\bottomrule
\end{tabular*}
\end{adjustbox}
\caption{Mean E0 group diagonals on the original validation inputs. This analysis is separate from the thinning runs.}
\label{tab:supp-coverage}
\end{minipage}
\end{table}

\paragraph{Sparse-region mixing.}
D also reduces mixing in sparse regions. Mean instances/classes per group fall from $2.48/2.34$ for S to $1.35/1.31$ for D; impurity falls from 36.2\% to 13.5\% (Table~\ref{tab:supp-sparse-mixing}). Impurity is one minus the fraction of validly labeled points belonging to the dominant semantic class in a group.

\begin{table}[H]
\centering
\begin{minipage}{.63\textwidth}
\centering
\tablefont
\renewcommand{\arraystretch}{1.15}
\begin{adjustbox}{max width=\linewidth}
\begin{tabular*}{\linewidth}{@{\extracolsep{\fill}}lrr@{}}
\toprule
Sparse-region statistic & S & D \\
\midrule
Instances per group & 2.48 & 1.35 \\
Classes per group & 2.34 & 1.31 \\
Impurity (\%) & 36.2 & 13.5 \\
\bottomrule
\end{tabular*}
\end{adjustbox}
\caption{Semantic and instance mixing in the sparsest 20\% of regions.}
\label{tab:supp-sparse-mixing}
\end{minipage}
\end{table}

\section{S2. Point Caps and Spatial Scale}
\label{sec:supp-context}

\paragraph{Point-cap mechanism and training.}
Retrained capped models trade accuracy for lower cost on clustered inputs. If a bucket exceeds $K$ points, we split it at the median along its longest spatial axis and recurse until each attention group contains at most $K$ points. Every input point is retained and receives an output. The cap therefore changes the context available within a group through spatial subdivision; it does not discard points or cap only keys and values. Each capped configuration in Table~\ref{tab:supp-cap} was retrained.

\begin{table}[H]
\centering
\begin{minipage}{1\textwidth}
\centering
\tablefont
\renewcommand{\arraystretch}{1.15}
\begin{adjustbox}{max width=\linewidth}
\begin{tabular*}{\linewidth}{@{\extracolsep{\fill}}lrrrrrr@{}}
\toprule
& \multicolumn{2}{c}{ScanNet200 Val} & \multicolumn{2}{c}{Normal input} & \multicolumn{2}{c}{Clustered input} \\
\cmidrule(lr){2-3}\cmidrule(lr){4-5}\cmidrule(lr){6-7}
Group cap & mIoU & $\Delta$ mIoU & ms & MiB & ms & MiB \\
\midrule
None (D) & 35.90 & -- & 51.0 & 2,180 & 390.46 & 6,899.87 \\
$K=256$ & 35.58 & $-0.32$ & 51.1 & 2,176 & 342.16 & 6,120.18 \\
$K=128$ & 34.78 & $-1.12$ & 51.3 & 2,152 & 318.61 & 5,450.90 \\
$K=64$ & 33.45 & $-2.45$ & 51.6 & 2,112 & 289.41 & 4,819.85 \\
\bottomrule
\end{tabular*}
\end{adjustbox}
\caption{Retrained point-cap configurations, preserving all points. Normal inputs use $B=4$ and a $102.4$K-point limit per sample; clustered inputs contain $2{,}097{,}152$ points in total with $B=4$. Measurements use RTX 4090 and AMP. Time is complete-forward latency; memory is peak allocated. Each capped group has at most $K$ points.}
\label{tab:supp-cap}
\end{minipage}
\end{table}

For $K=256/128/64$, clustered-input latency decreases by $12.37\%/\allowbreak18.40\%/\allowbreak25.88\%$, and memory by $11.30\%/\allowbreak21.00\%/\allowbreak30.15\%$. The corresponding accuracy losses are $0.32/1.12/2.45$ points. Normal-input latency does not improve. We retain uncapped spatial context by default; the cap is an optional cost--accuracy trade-off for unusually large groups.

\paragraph{Scale selection and fixed-weight sensitivity.}
Fine-tuning across the evaluated datasets selects $W=20$ stage-local voxels as the best common scale. At an initial voxel size of $0.02$ m, this gives cubic widths $0.4/0.8/1.6/3.2/6.4$ m at E0--E4. To measure inference sensitivity separately, we keep the trained $W=20$ D checkpoint fixed and use $W=16$, 20, and 24, scaling anisotropic dimensions and shifts together. Table~\ref{tab:supp-width} reports this fixed-weight sweep on ScanNet200 validation. The maximum mIoU decrease from $W=20$ is 0.48 points, while larger groups increase inference cost.

\begin{table}[H]
\centering
\begin{minipage}{.70\textwidth}
\centering
\tablefont
\renewcommand{\arraystretch}{1.15}
\begin{adjustbox}{max width=\linewidth}
\begin{tabular*}{\linewidth}{@{\extracolsep{\fill}}rrrrr@{}}
\toprule
$W$ & E0 width (m) & mIoU & ms & MiB \\
\midrule
16 & 0.32 & 35.42 & 47.6 & 2,042 \\
20 & 0.40 & 35.90 & 51.0 & 2,180 \\
24 & 0.48 & 35.65 & 58.3 & 2,465 \\
\bottomrule
\end{tabular*}
\end{adjustbox}
\caption{Fixed-weight width sensitivity. Profiling uses RTX 4090, AMP, $B=4$, and a $102.4$K-point limit per sample. Each row uses the same trained D weights.}
\label{tab:supp-width}
\end{minipage}
\end{table}

\section{S3. Occupancy and Complete-Forward Cost}
\label{sec:supp-occupancy}

\paragraph{Observed occupancy.}
The real-data inputs in our occupancy evaluation do not reach the concentration of the clustered benchmark. Across $84{,}566{,}637$ nonempty E0--E4 buckets, the largest contains $2{,}717$ points and none contains $4{,}096$ or more. The clustered input reaches $6{,}067$ points in one bucket. Table~\ref{tab:supp-occupancy} details the measured validation inputs. The p99 intervals span the stage-wise percentiles; they are not a pooled percentile or a confidence interval. These counts characterize the evaluated data, not a theoretical occupancy bound.

\begin{table}[H]
\centering
\begin{minipage}{1\textwidth}
\centering
\tablefont
\renewcommand{\arraystretch}{1.15}
\begin{adjustbox}{max width=\linewidth}
\begin{tabular*}{\linewidth}{@{\extracolsep{\fill}}llrrrr@{}}
\toprule
Dataset & Evaluation inputs & Nonempty buckets & E0--E4 p99 & Maximum & $\geq 4{,}096$ \\
\midrule
ScanNet200 Val & 312 full scenes & 489,348 & 828--1,353 & 2,717 & 0 \\
S3DIS & 68 full rooms (Area 5) & 150,488 & 809--1,898 & 2,399 & 0 \\
SensatUrban Val & 236 urban tiles & 225,743 & 793--1,399 & 2,205 & 0 \\
SemanticKITTI Val & 4,071 LiDAR frames & 13,291,092 & 259--545 & 2,265 & 0 \\
nuScenes Val & 6,019 LiDAR frames & 70,409,966 & 75--383 & 1,275 & 0 \\
\midrule
Total & All inputs above & 84,566,637 & -- & 2,717 & 0 \\
\bottomrule
\end{tabular*}
\end{adjustbox}
\caption{Nonempty-bucket occupancy on complete validation inputs. Counts aggregate E0--E4. The listed S3DIS occupancy inputs are separate from its six-fold accuracy evaluation.}
\label{tab:supp-occupancy}
\end{minipage}
\end{table}

\paragraph{Complete-forward protocol.}
The clustered complete forward fits within 6.74 GiB. We measure the uncapped D model on one RTX 4090 with AMP, $B=4$, and $2{,}097{,}152$ total points. The measured forward includes bucket construction, routing, feature rearrangement, attention, LiteCPE, the encoder, the decoder, and the segmentation head. Peak allocated memory includes the model, inputs, and activations. For each input regime we use three geometry seeds and 30 measurements per seed, reporting the pooled median latency over all 90 measurements and the maximum peak allocated memory. The matched $B=4$ fixed-density measurement is shown alongside the clustered result in Table~\ref{tab:supp-full-forward}; it is distinct from the original $B=1$ backbone-scaling experiment in the main paper.

\begin{table}[H]
\centering
\begin{minipage}{.82\textwidth}
\centering
\tablefont
\renewcommand{\arraystretch}{1.15}
\begin{adjustbox}{max width=\linewidth}
\begin{tabular*}{\linewidth}{@{\extracolsep{\fill}}lrr@{}}
\toprule
Input regime ($B=4$) & Latency (ms) & Peak (MiB) \\
\midrule
Fixed density & 1,832.29 & 18,383.93 \\
Clustered occupancy & 390.46 & 6,899.87 \\
\bottomrule
\end{tabular*}
\end{adjustbox}
\caption{Complete-forward measurements for the same uncapped D architecture and total point count. Latency and memory use the median/max protocol described in the text.}
\label{tab:supp-full-forward}
\end{minipage}
\end{table}

\paragraph{Why pooling limits deep computation.}
Spatial pooling merges more of the clustered points at coarse stages. Table~\ref{tab:supp-stage-counts} shows one representative geometry seed, not an average over seeds. Only 1,080 clustered points reach E4, compared with approximately 442,000 in the matched fixed-density input. The decoder restores outputs for all input points. This stage-wise reduction explains why shallow attention-pair counts alone do not determine the cost of the complete hierarchy.

\begin{table}[H]
\centering
\begin{minipage}{.82\textwidth}
\centering
\tablefont
\renewcommand{\arraystretch}{1.15}
\begin{adjustbox}{max width=\linewidth}
\begin{tabular*}{\linewidth}{@{\extracolsep{\fill}}lrr@{}}
\toprule
Stage & Fixed density & Clustered occupancy \\
\midrule
E0 & 2,097,152 & 2,097,152 \\
E1 & $\sim$2,040,000 & $\sim$424,000 \\
E2 & $\sim$1,800,000 & $\sim$58,600 \\
E3 & $\sim$1,190,000 & 7,776 \\
E4 & $\sim$442,000 & 1,080 \\
\bottomrule
\end{tabular*}
\end{adjustbox}
\caption{Stage point counts from one geometry seed. Approximate values retain the precision of the recorded measurements.}
\label{tab:supp-stage-counts}
\end{minipage}
\end{table}

\section{S4. Other Local-Attention Implementations}
\label{sec:supp-layer}

\paragraph{Matched inputs and measurement scope.}
Our layer runs faster on normal inference inputs, whereas Flash3D is faster on the clustered input. Table~\ref{tab:supp-local-attention} compares FlexBucket, Flash3D~\citep{chen2025flash3d}, and Swin3D~\citep{yang2025swin3d} on identical coordinates and features. We use RTX 4090, FP16 Q/K/V, $B=4$, feature dimension 64, and four attention heads. Normal inputs contain 409,600 points in total; clustered inputs contain 2,097,152. Timing begins with GPU-resident inputs and includes indexing, feature rearrangement, local attention, and restoration of the original point order. All methods return features of the same dimensionality in the original point order.

\begin{table}[H]
\centering
\begin{minipage}{1\textwidth}
\centering
\tablefont
\renewcommand{\arraystretch}{1.15}
\begin{adjustbox}{max width=\linewidth}
\begin{tabular*}{\linewidth}{@{\extracolsep{\fill}}lrrrrrr@{}}
\toprule
& \multicolumn{3}{c}{Normal input: 409,600 points} & \multicolumn{3}{c}{Clustered input: 2,097,152 points} \\
\cmidrule(lr){2-4}\cmidrule(lr){5-7}
Method & Build (ms) & Full layer (ms) & Peak (MiB) & Build (ms) & Full layer (ms) & Peak (MiB) \\
\midrule
FlexBucket & 0.25 & 1.56 & 293.76 & 0.51 & 26.21 & 4,689.29 \\
Flash3D & 10.46 & 11.71 & 3,491.66 & 1.75 & 6.74 & 4,893.52 \\
Swin3D & 44.51 & OOM & -- & OOM & OOM & -- \\
\bottomrule
\end{tabular*}
\end{adjustbox}
\caption{Single-layer execution, not complete-backbone inference. Full-layer time includes indexing and feature layout. OOM denotes an observed out-of-memory failure of the tested native implementation. Peak allocated memory is reported only for completed layer executions.}
\label{tab:supp-local-attention}
\end{minipage}
\end{table}

FlexBucket and Swin3D use the same unshifted cubic partition with $W=20$. Flash3D uses its official PSH implementation with 512-slot buckets, preserving all points through overflow reassignment and padding attention buckets to capacity. Thus, inputs are matched while each implementation retains its grouping and execution policy. FlexBucket preserves complete spatial-bucket membership. We use 10 warm-up iterations and 30 timed repetitions, CUDA events with synchronization, median latency, and the maximum peak allocated memory after resetting the peak counter. Reserved or cached memory is not substituted for allocated memory. Swin3D runs out of memory during attention on normal inputs and during indexing on clustered inputs. These results characterize the tested layer implementations; the internal B-to-D accuracy ablation separately isolates the gain from dual shapes.

\section{S5. Independent Training Runs}
\label{sec:supp-variance}

The repeated training runs support improvements on four datasets and comparable ScanNet accuracy. We train PTv3~\citep{wu2024point} and D three times each under the corresponding paper protocols. Table~\ref{tab:supp-training-statistics} reports mIoU means, sample standard deviations, and two-sided Welch tests; Table~\ref{tab:supp-training-runs} gives the individual scores. Runs are treated as independent samples, not paired observations.

\begin{table}[H]
\centering
\begin{minipage}{1\textwidth}
\centering
\tablefont
\renewcommand{\arraystretch}{1.15}
\begin{adjustbox}{max width=\linewidth}
\begin{tabular*}{\linewidth}{@{\extracolsep{\fill}}lrrrr@{}}
\toprule
Dataset & PTv3 mean$\pm$SD & D mean$\pm$SD & Mean gain & Welch $p$ \\
\midrule
ScanNet & $77.50\pm0.08$ & $77.60\pm0.06$ & 0.10 & 0.144790 \\
ScanNet200 & $35.18\pm0.06$ & $35.89\pm0.06$ & 0.71 & 0.000119 \\
S3DIS Area 5 & $73.39\pm0.13$ & $74.11\pm0.15$ & 0.72 & 0.003525 \\
SemanticKITTI & $70.80\pm0.08$ & $71.21\pm0.10$ & 0.41 & 0.005111 \\
SensatUrban & $55.60\pm0.07$ & $55.90\pm0.09$ & 0.30 & 0.010171 \\
\bottomrule
\end{tabular*}
\end{adjustbox}
\caption{Independent-training statistics. Each model has three runs per dataset. SD uses denominator $n-1$; $p$-values are from separate two-sided Welch tests.}
\label{tab:supp-training-statistics}
\end{minipage}
\end{table}

\begin{table}[H]
\centering
\begin{minipage}{1\textwidth}
\centering
\tablefont
\renewcommand{\arraystretch}{1.15}
\begin{adjustbox}{max width=\linewidth}
\begin{tabular*}{\linewidth}{@{\extracolsep{\fill}}lrrrcrrr@{}}
\toprule
& \multicolumn{3}{c}{PTv3} && \multicolumn{3}{c}{D} \\
\cmidrule(lr){2-4}\cmidrule(lr){6-8}
Dataset & Run 1 & Run 2 & Run 3 && Run 1 & Run 2 & Run 3 \\
\midrule
ScanNet & 77.42 & 77.57 & 77.51 && 77.54 & 77.65 & 77.61 \\
ScanNet200 & 35.12 & 35.18 & 35.24 && 35.84 & 35.95 & 35.88 \\
S3DIS Area 5 & 73.25 & 73.51 & 73.41 && 73.96 & 74.26 & 74.11 \\
SemanticKITTI & 70.72 & 70.88 & 70.80 && 71.11 & 71.30 & 71.22 \\
SensatUrban & 55.53 & 55.67 & 55.60 && 55.81 & 55.98 & 55.91 \\
\bottomrule
\end{tabular*}
\end{adjustbox}
\caption{Individual mIoU scores underlying Table~\ref{tab:supp-training-statistics}. Run numbers identify entries within each model; they do not define paired seeds between models.}
\label{tab:supp-training-runs}
\end{minipage}
\end{table}

The four gains outside ScanNet have $p<0.05$. ScanNet's 0.10-point mean difference has $p=0.145$ and does not establish a significant improvement. The $35.89\pm0.06$ ScanNet200 estimate summarizes new independent training runs; the $35.90$ baseline in the cap, thinning, and scale studies is the original D reference. Similarly, the S3DIS Area 5 statistics here are distinct from the six-fold score: the latter pools per-class intersections and unions across areas and then averages class IoUs, yielding 79.16 for D and 77.70 for PTv3.

\section{S6. Routing and Model Configuration}
\label{sec:supp-routing-configuration}

\paragraph{Routing construction.}
The dense routing path groups points without sorting or changing spatial-bucket membership. Let $k_i$ be an injective linearization of the batch-aware key $(b_i,\lfloor(\mathbf v_i+\boldsymbol\delta)\oslash\mathbf h\rfloor)$, with $G$ addressable cells. Batch offsets occupy disjoint ranges. The following zero-based pseudocode constructs the forward index $P$, inverse index $I$, and boundaries $\tau$:
\begin{enumerate}
\item Initialize counts $a[0:G]=0$.
\item For each point $i$ in parallel, atomically increment $a[k_i]$.
\item Set $o[k]=\mathbf 1[a[k]>0]$ and $j=\operatorname{exclusiveScan}(o)$. Then $M=\sum_k o[k]$.
\item For occupied $k$, set $n[j[k]]=a[k]$. Form $\tau=[0;\operatorname{cumsum}(n)]$.
\item Initialize cursors $t[0:M]=\tau[0:M]$.
\item For each point $i$ in parallel, let $g=j[k_i]$ and atomically reserve $s=\operatorname{fetchAdd}(t[g],1)$. Set $P[s]=i$ and $I[i]=s$.
\end{enumerate}
Thus $X[P]$ packs each bucket contiguously and $Y_{\mathrm{packed}}[I]$ restores original point order. Parallel execution may change within-bucket order; attention equivariance makes this immaterial. Every point appears once per partition. This construction uses Flash3D-based routing primitives~\citep{chen2025flash3d}.

\paragraph{Stored indices and construction workspace.}
$P$, $I$, and $\tau$ retain $2N+M+1$ indices per partition, or $\mathcal O(N+M)$ index space. The dense path also scans the addressable grid, requiring $\mathcal O(N+G)$ construction work and temporary space. These buffers are distinct from the retained index arrays and attention's occupancy-dependent work. The four-partition unique-voxel build at $2.1$M points takes $6.377$ ms and $619.94$ MiB peak allocated memory.

\paragraph{Attention backend.}
Timings use FlashAttention-2 v2.8.3 with packed QKV and \texttt{cu\_seqlens}. Applying scaled dot-product attention separately to each bucket realizes the same mathematical operator; it is not a measured alternative here. The additional $B=4$ complete-forward profile batches at most 60,000 whole segments per physical call. This respects launch limits while keeping each bucket intact.

\paragraph{Stage-local configuration.}
Table~\ref{tab:supp-stage-config} gives the main D configuration. Encoder transitions double voxel width; decoder Dj uses encoder Ej's spatial resolution, executing D3 through D0. Cubes always span 20 current-stage voxels. The mask sequence $000,111,110,101,011,100,010,001$ restarts per stage: a two-block stage uses its first two masks and E3 uses its first six. For each shape $\mathbf h$, the offset is $\mathbf s\odot\lfloor\mathbf h/2\rfloor$.

\begin{table}[H]
\centering
\begin{minipage}{1\textwidth}
\centering
\tablefont
\renewcommand{\arraystretch}{1.15}
\begin{adjustbox}{max width=\linewidth}
\begin{tabular*}{\linewidth}{@{\extracolsep{\fill}}lrrrrrlrrr@{}}
\toprule
Stage & $C$ & Blocks & Heads & Voxel (m) & Cube (m) & Anisotropic shape A & $K$ & $R$ & $\nu$ \\
\midrule
E0 & 32 & 2 & 2 & 0.02 & 0.4 & -- & 3 & 8 & 8 \\
E1 & 64 & 2 & 4 & 0.04 & 0.8 & $(20,18,22)$ & 3 & 16 & 8 \\
E2 & 128 & 2 & 8 & 0.08 & 1.6 & $(20,16,25)$ & 5 & 64 & 16 \\
E3 & 256 & 6 & 16 & 0.16 & 3.2 & $(20,18,22)$ & 5 & 128 & 32 \\
E4 & 512 & 2 & 32 & 0.32 & 6.4 & $(20,19,21)$ & 5 & 256 & 64 \\
\midrule
D0 & 64 & 2 & 4 & 0.02 & 0.4 & -- & 3 & 16 & 8 \\
D1 & 64 & 2 & 4 & 0.04 & 0.8 & -- & 3 & 16 & 8 \\
D2 & 128 & 2 & 8 & 0.08 & 1.6 & -- & 5 & 64 & 16 \\
D3 & 256 & 2 & 16 & 0.16 & 3.2 & -- & 5 & 128 & 32 \\
\bottomrule
\end{tabular*}
\end{adjustbox}
\caption{Main D configuration at $0.02$-m input voxel size. Cube and anisotropic dimensions are stage-local. In E1--E4, consecutive blocks alternate anisotropic shape A with B, obtained by swapping X/Y. E0 and decoder stages use cubes only. Here $K$ is the LiteCPE stencil width, distinct from the point cap in S2.}
\label{tab:supp-stage-config}
\end{minipage}
\end{table}

E1--E4 assign half the heads to cubes and half to the anisotropic view. The head sets remain fixed while anisotropic X/Y dimensions alternate. For example, E2 uses $(20,16,25)$ with zero shift, then $(16,20,25)$ with shift $(8,10,12)$. All heads in E0 and the decoder use cubes.

\paragraph{LiteCPE parameters.}
The projections are $W_{\mathrm{in}}\in\mathbb R^{R\times C}$, $W_f\in\mathbb R^{R\times3}$, and $W_{\mathrm{out}}\in\mathbb R^{C\times R}$. The gate is a two-layer $R\to\nu\to K^3$ network, with $\nu=\max(8,R/4)$. Its final layer starts at zero, so multiplicative gates begin at one; the fine-position residual's scalar coefficient also begins at zero. The cell width is one stage-local voxel. Table~\ref{tab:supp-stage-config} specifies encoder and decoder stencils and ranks. The positional-encoding parameter reduction ($31.96$M to $1.50$M, $95.3\%$) and total model reduction ($46.2$M to $15.7$M, $66.0\%$) use different denominators.

\section{S7. Timing Protocols and Evaluation Conventions}
\label{sec:supp-timing-conventions}

\paragraph{Construction input geometry.}
The main construction curve tiles scene points and reports $5.29$ ms at $2.1$M points. The occupancy benchmark instead uses unique-voxel inputs and reports $6.377$ ms at fixed density. Both use $B=4$ and build four partitions from GPU-resident coordinates, excluding feature gathering and attention. The geometry differs, so the two values are separate measurements.

\paragraph{Component profile and complete-forward latency.}
The normalized component figure uses 8K-point tiles; the backbone-scaling table uses 4K-point tiles. Both use RTX 4090, AMP, and $B=1$, but different geometry and component versus complete-forward measurement protocols. Changing the tiles changes occupancy and the points retained after pooling. Table~\ref{tab:supp-absolute-components} supplies absolute component medians for the normalized figure.

\begin{table}[H]
\centering
\begin{minipage}{.9\textwidth}
\centering
\tablefont
\renewcommand{\arraystretch}{1.15}
\begin{adjustbox}{max width=\linewidth}
\begin{tabular*}{\linewidth}{@{\extracolsep{\fill}}lrrr@{}}
\toprule
Component & PTv3 (ms) & FlexPT (ms) & Decrease \\
\midrule
Organization & 161.883 & 24.223 & 85.0\% \\
Feature layout & 61.505 & 54.372 & 11.6\% \\
Attention & 191.881 & 135.541 & 29.4\% \\
Position encoding & 514.775 & 290.023 & 43.7\% \\
Other network & 500.656 & 494.602 & 1.2\% \\
\midrule
Sum of medians & 1,430.700 & 998.761 & 30.2\% \\
\bottomrule
\end{tabular*}
\end{adjustbox}
\caption{Absolute component medians for the 8K-tile profile. Organization is serialization or routing; feature layout includes gather, packing, and inverse permutation. The sum of component medians is distinct from the median complete-forward latency measured on 4K tiles.}
\label{tab:supp-absolute-components}
\end{minipage}
\end{table}

The attention and PE reductions are $29.4\%$ and $43.7\%$; the component-median sum decreases by $30.2\%$. The separate full-forward table decreases from $1957.00$ to $1461.71$ ms, or $25.3\%$. These are different measured quantities, not interchangeable totals.

\paragraph{Scope of the additional measurements.}
The S3 profile uses the specified D architecture with fixed randomly initialized weights to measure complete-forward cost, separately from trained-model accuracy. It uses $B=4$, three geometry seeds, and 30 repetitions per seed. S4 instead measures one FP16 layer with $C=64$ and four heads, including indexing, feature layout, attention, and order restoration. Its $1.56/26.21$ ms normal/clustered timings are not whole-network latency. Normal inference inputs use a $102.4$K-point limit per sample, distinct from S2's per-group caps. Capped accuracy configurations are retrained; thinning and width sensitivity retain their trained checkpoints.

\paragraph{Six-fold S3DIS.}
For class $c$ and area $a$, let $I_{a,c}$ and $U_{a,c}$ be intersection and union counts. We compute
\[
\mathrm{mIoU}=\frac{100}{C_{\mathrm{cls}}}\sum_{c=1}^{C_{\mathrm{cls}}}
\frac{\sum_a I_{a,c}}{\sum_a U_{a,c}}.
\]
This pools counts across areas before averaging over evaluated classes, yielding $79.16/77.70$ for D/PTv3. It is not the arithmetic mean of the six area-level mIoUs. Area 5 training statistics remain a separate evaluation.

\clearpage
\section{S8. Geometric Illustrations}
\captionsetup{font=flexptlongcaption}
\label{sec:supp-geometric-illustrations}
Figure~\ref{fig:supp-geometric-mechanisms} illustrates the three core geometric mechanisms of FlexBuckets using schematic 3D indoor point clouds. Section S1 reports the corresponding measured group statistics on ScanNet200.

\vspace{8pt}
\begin{center}
\includegraphics[width=\textwidth]{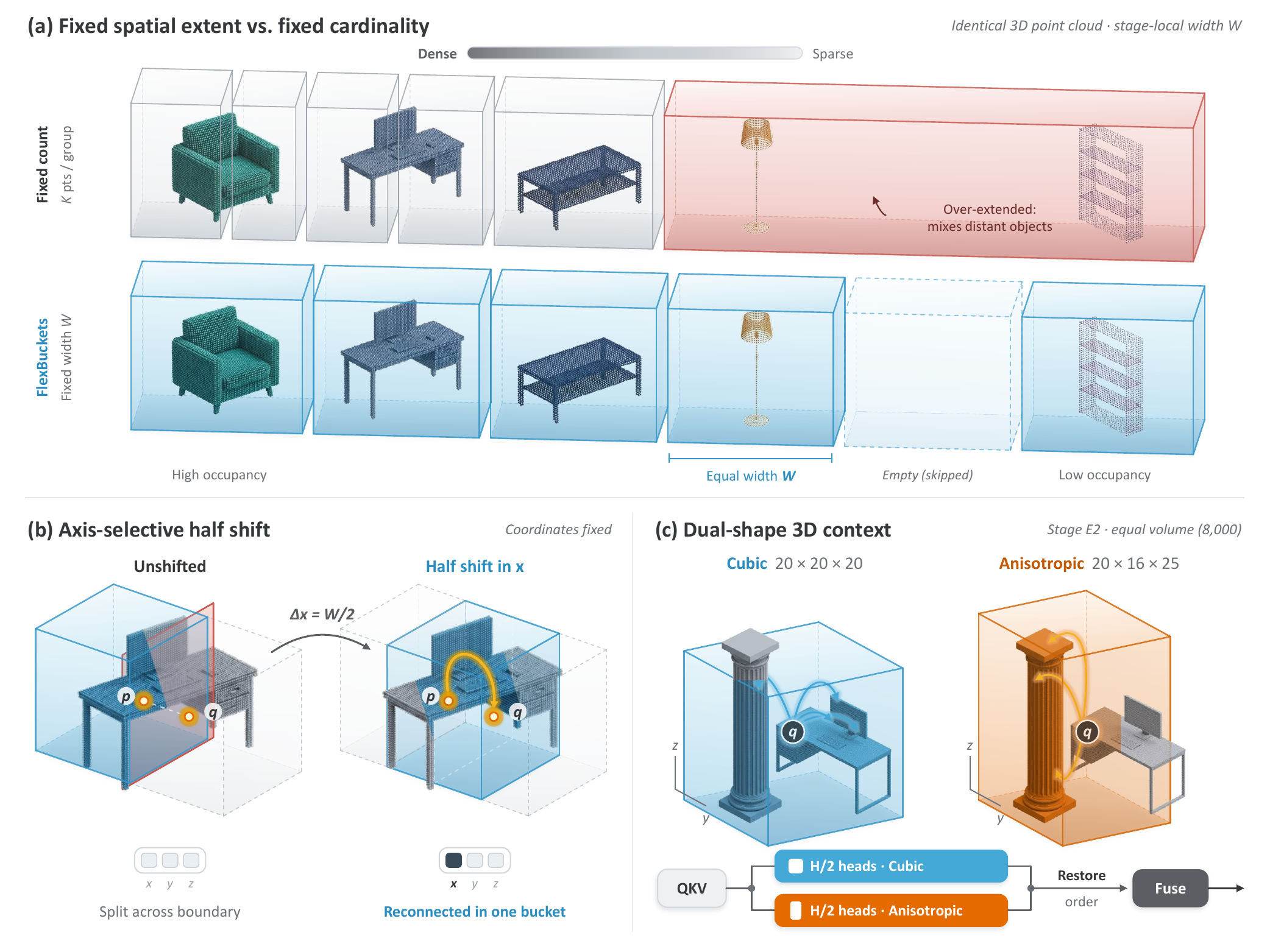}
\captionof{figure}[Geometric mechanisms of FlexBuckets.]{Geometric mechanisms of FlexBuckets.\par\smallskip (a) Fixed spatial extent versus fixed cardinality on a schematic 3D indoor scene whose sampling density decreases from left to right. Equal-cardinality grouping ($K$ points per group) fragments dense objects such as the armchair and desk into narrow slices while over-extending across empty space in sparse regions to merge distant objects such as the floor lamp and bookshelf. FlexBuckets instead impose a uniform stage-local width $W$ that preserves local object structure with occupancy-adaptive group sizes; empty grid cells contain zero points and are skipped by exact routing.\par\smallskip (b) Axis-selective half shift on a stationary 3D desk point cloud. Neighboring surface points $p$ and $q$ are separated by an unshifted partition boundary (mask $000$) and reconnected within one bucket after an $x$-axis shift of $\Delta x = W/2$ (mask $100$). Masks $000$ and $100$ are shown in isolation; Section S6 specifies the complete stage-wise mask schedule.\par\smallskip (c) Dual-shape 3D context at stage E2 comparing equal-volume cubic $(20,20,20)$ and anisotropic $(20,16,25)$ partitions (volume $8{,}000$ stage-local voxels) around the same query $q$. The cubic view captures horizontal tabletop structure along $y$, whereas the tall anisotropic view captures vertical pillar structure along $z$. Both views share a QKV projection with $H/2$ heads each, and outputs are restored to the original point order before head fusion. All 3D scenes are schematic.}
\label{fig:supp-geometric-mechanisms}
\end{center}

\end{document}